\RequirePackage[svgnames,table]{xcolor}
\documentclass[10pt,letterpaper,twocolumn]{template/style}
\usepackage{graphicx}
\usepackage{float,epstopdf}
\usepackage{bbm}

\usepackage{microtype}

\usepackage[numbers]{natbib}
\setcitestyle{square}

\usepackage{subcaption}
\usepackage{booktabs}

\usepackage{amsmath}
\usepackage{amssymb}
\usepackage{mathtools}
\usepackage{amsthm}
\usepackage{dsfont}
\usepackage{makecell}
\usepackage{multirow} 
\usepackage{amsfonts} 
\usepackage{mathrsfs}
\usepackage[amssymb, thickqspace]{SIunits}
\DeclareFontFamily{U}{rsfs}{\skewchar\font127}
\DeclareFontShape{U}{rsfs}{m}{n}{%
  <5> <5.5> <6> rsfs5
  <7> rsfs7
  <8> <9> <10> <10.95> <12> <14.4> <17.28> <20.74> <24.88> rsfs10
}{}
\DeclareFontShape{OML}{eur}{m}{n}{%
  <5> <5.5> <6> <7> <8> <9> gen * eurm
  <10> <10.95> <12> <14.4> <17.28> <20.74> <24.88> eurm10
}{}
\usepackage{enumitem}
\usepackage{pgfplotstable}
\pgfplotsset{compat=1.18}
\usepackage{lipsum}		

\usepackage{microtype}
\usepackage{graphicx}
\usepackage{booktabs} 
\usepackage[table]{xcolor}
\usepackage{arydshln}
\usepackage[normalem]{ulem} 

\usepackage{cases}
\usepackage{wrapfig}

\usepackage{url}

\usepackage{thmtools}
\usepackage{thm-restate}

\definecolor{huskypurple}{HTML}{4B2E83}

\usepackage{titletoc}

\usepackage{listings}
\lstdefinestyle{promptstyle}{
  basicstyle=\ttfamily\footnotesize,
  breaklines=true,
  breakautoindent=false,
  breakindent=0pt,
  postbreak=\mbox{\textcolor{gray}{$\hookrightarrow$}\space},
  columns=fullflexible,
  keepspaces=true,
  frame=single,
  framesep=5pt,
  xleftmargin=6pt,
  xrightmargin=6pt,
  aboveskip=8pt,
  belowskip=8pt,
  showstringspaces=false,
}

\usepackage{fontawesome5}   

\makeatletter
\def\munderbar#1{\underline{\sbox\tw@{$#1$}\dp\tw@\z@\box\tw@}}
\makeatother

\AddToHook{cmd/appendix/before}{%
  \setcounter{axiom}{0}%
}

\newcommand{\be}{\begin{equation}}
\newcommand{\ee}{\end{equation}}
\newcommand{\bea}{\begin{equation*}\begin{aligned}}
\newcommand{\eea}{\end{aligned}\end{equation*}}

\usepackage{bm}
\usepackage{algorithm}
\usepackage{algpseudocode}
\usepackage[capitalize,nameinlink]{cleveref}
\crefname{algorithm}{Algorithm}{Algorithms}
\newcommand{\PaperTitle}{Decoupled Backbone Adaptation and Adapter Recovery for Modality-Incremental and Lifelong Person Re-Identification}
\title{\fontsize{16.5}{20}\selectfont\PaperTitle}
\runningtitle{\PaperTitle}

\newcommand{\affmark}[1]{%
  \textsuperscript{%
    {\usefont{T1}{pbk}{m}{n}\textcolor{BgPrimary600}{\textbf{#1}}}%
  }%
}
\author{Yongtai Deng\affmark{1}, Jialong Zuo\affmark{1}, Hanyu Zhou\affmark{1}, Rui Jin\affmark{1},
Huiying Xu\affmark{2}, Xinzhong Zhu\affmark{2}, Nong Sang\affmark{1}, Changxin Gao\affmark{1†}\\
\affmark{1}\,Huazhong University of Science and Technology\qquad
\affmark{2}\,Zhejiang Normal University\\
{\footnotesize\affmark{†}Corresponding author}
}

\begin{document}
\flushbottom
\setlength{\parskip}{.5\baselineskip plus 3pt minus 1pt}
\setlength{\parfillskip}{0pt plus .65\columnwidth}
\widowpenalty=5000
\hyphenation{parameters sequences}
\renewcommand{\dbltopfraction}{.84}
\begin{abstract}
\vspace{-1mm}
\section*{Abstract}
Existing lifelong person re-identification (LReID) studies mostly assume a single visible modality or a fixed cross-modal setting, overlooking practical Modality-Incremental Person Re-Identification (MI-ReID) deployments where diverse query modalities arrive progressively. Under such large cross-modal shifts, coupling new-task adaptation with retention constraints on a shared backbone severely restricts model plasticity. We find that historical capabilities are not permanently lost after unconstrained backbone updates, but can be recovered post-hoc by realigning task-specific encoding pathways using shared visual inputs. Accordingly, we propose Backbone Adaptation and Adapter Recovery (BAAR) to decouple historical recovery from new-task adaptation. BAAR first freely adapts the shared backbone to the current task without retention constraints, preserving full plasticity. It then freezes the backbone and reuses the RGB images readily available at each stage as proxies to train lightweight paired adapters against the previous-stage model, restoring historical pathways while maintaining compatibility with fixed galleries. To systematically evaluate MI-ReID, we establish MI-Bench, a six-stage benchmark supporting both standard and re-indexing-free retrieval protocols. Extensive experiments on MI-Bench and established LReID benchmarks show that BAAR achieves strong adaptability and near-zero forgetting, surpassing the strongest MI-Bench competing method by 20.07\% and 21.40\% in mAP under the two protocols. The code and benchmark will be made publicly available.
\end{abstract}

\maketitle
\section{Introduction}
\label{sec:intro}

\begin{figure}[t]
\centering
\includegraphics[width=0.98\linewidth]{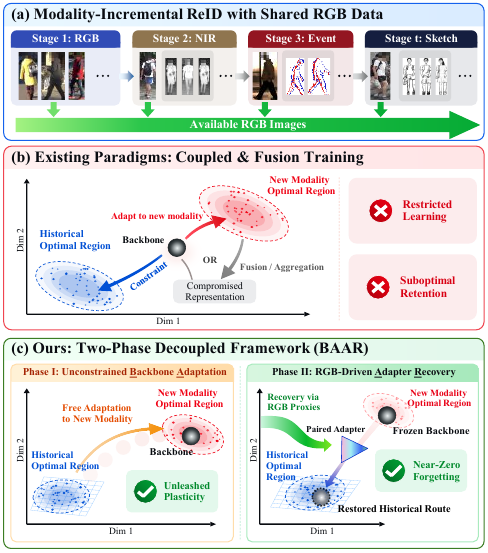}
\caption{Conceptual illustration of MI-ReID and learning paradigms. (a) Diverse query modalities arrive sequentially, with RGB images available across stages as shared proxy inputs. (b) Existing coupled training or parameter fusion compromises between new-modality adaptation and historical retention. (c) BAAR decouples unconstrained backbone adaptation (Phase~I) from RGB-driven paired adapter recovery (Phase~II), achieving both full plasticity and near-zero forgetting.}
\label{fig:introduction}
\end{figure}
Person re-identification (ReID) aims to retrieve the same person across non-overlapping camera views~\cite{ye2021deep}. As real-world surveillance systems operate in dynamic environments with continuously arriving data, lifelong person re-identification (LReID) has attracted growing interest~\cite{pu2021lifelong,wu2021generalising}.
However, existing LReID studies typically assume a single visible (RGB) modality~\cite{xu2024distribution,xu2025dask} or fixed cross-modal settings~\cite{luo2025lifelong,cui2026ckda}, whereas long-term deployments often need to progressively incorporate diverse query modalities, such as near-infrared, thermal, or sketch images~\cite{wu2017rgb,nguyen2017person,zuo2026reid5o} (\cref{fig:introduction}(a)).
Meanwhile, privacy constraints prohibit retaining historical raw images, and re-encoding large-scale historical galleries incurs prohibitive computational costs~\cite{cui2024learning,cui2025bi}.
This Modality-Incremental Person Re-Identification (MI-ReID) scenario requires effective adaptation to newly introduced query modalities while preserving each previously learned modality's compatibility with its corresponding RGB gallery cached at initial deployment.

Existing continual learning paradigms struggle to meet both requirements. Adapting to a markedly different modality demands substantial backbone updates, inducing severe representation drift on earlier tasks~\cite{kirkpatrick2017overcoming,pu2021lifelong}. Replay-based methods~\cite{ge2022lifelong,yu2023lifelong} mitigate this drift with buffered samples but violate privacy constraints, whereas exemplar-free methods~\cite{xu2025dask} impose in-training retention constraints via knowledge distillation~\cite{li2017learning,sun2022patch}, vision-language prompting~\cite{wen2026prompt,xu2026vision,liu2026distribution}, or modular adapters~\cite{peng2026dynamic,qian2026adalreid}. Under large cross-modal shifts, coupling retention with adaptation on a shared backbone creates an acute trade-off (\cref{fig:introduction}(b)): strict constraints stifle new-modality learning, while loose constraints fail to prevent feature drift. Post-training parameter fusion~\cite{xu2024lstkc,xu2025long} similarly compromises modality-specific representations when merging weights across heterogeneous modalities.

Underlying these paradigms is the assumption that unconstrained backbone updates permanently overwrite past knowledge, making in-training retention constraints indispensable. However, we find that earlier task capabilities are not permanently lost after unconstrained fine-tuning, but can be recovered post-hoc by realigning task-specific encoding pathways with the previous-stage model. Crucially, such realignment requires no historical data, as any shared input processed by both models exposes their representation discrepancy. As the most accessible modality in practical surveillance, RGB pedestrian images are present in each stage's training data across LReID and MI-ReID (\cref{fig:introduction}(a)), serving as ready-made proxy inputs to compensate for backbone drift after new-task learning.

Building on this insight, we propose Backbone Adaptation and Adapter Recovery (BAAR), which equips a shared visual backbone with modality-specific tokenizers and task-specific LoRA adapter pairs~\cite{hu2021lora} across two sequential phases, as shown in \cref{fig:introduction}(c). \textbf{Phase I (Unconstrained Backbone Adaptation)} fine-tunes the shared backbone and current-modality tokenizer on current-stage data without retention constraints. \textbf{Phase II (RGB-Driven Adapter Recovery)} freezes the updated backbone and tokenizers, training lightweight paired adapters for each earlier task to match the frozen previous-stage model using current-stage RGB proxies. 
As recovery updates only task-specific adapters, BAAR avoids shared-parameter gradient interference while aligning historical query and gallery pathways for both standard and re-indexing-free retrieval.

As existing LReID benchmarks cover only single-modality domain shifts or fixed modality pairs, we introduce \textbf{MI-Bench}, a six-stage benchmark spanning RGB, near-infrared, event, color-pencil, thermal, and sketch queries under both standard re-indexing and re-indexing-free protocols. Across MI-Bench and established LReID settings, BAAR preserves the plasticity of unconstrained fine-tuning with near-zero forgetting.

Our main contributions are threefold:
\begin{itemize}
    \item \textbf{Decoupled two-phase framework (BAAR).} We propose BAAR, which uses readily available RGB proxies to decouple unconstrained backbone adaptation from adapter-based pathway recovery, eliminating the plasticity-stability conflict in shared parameters.
    \item \textbf{New task and benchmark (MI-Bench).} We formulate Modality-Incremental Person Re-Identification (MI-ReID) and establish the six-stage \textbf{MI-Bench} for systematic evaluation under both standard re-indexing and re-indexing-free protocols.
    \item \textbf{Substantial advances over the state of the art.} Extensive evaluations across MI-Bench and established visible-light, cloth-hybrid, visible-infrared, and re-indexing-free LReID benchmarks show superior adaptation with near-zero forgetting, surpassing the strongest MI-Bench baseline by 20.07\% and 21.40\% in mAP under both protocols.

\end{itemize}

\section{Related Work}
\label{sec:relatedwork}

\subsection{Lifelong Person Re-Identification}

Lifelong person re-identification studies knowledge acquisition and retention under sequential domain shifts~\cite{pu2021lifelong,wu2021generalising}.
Existing methods mitigate forgetting through historical exemplar replay~\cite{ge2022lifelong,yu2023lifelong}, while exemplar-free approaches transfer historical knowledge through feature distillation~\cite{sun2022patch}, distributional prototypes~\cite{xu2024distribution,zhou2025distribution}, and style-based distribution replay~\cite{xu2025dask}.
Other studies explore parameter fusion~\cite{xu2024lstkc,li2024exemplar}, vision-language guidance~\cite{wen2026prompt,xu2026vision,liu2026distribution}, and modular adaptation~\cite{peng2026dynamic} to better reconcile new and old knowledge.
The task has also expanded from conventional domain-incremental learning to cloth-hybrid~\cite{cui2025dkc} and visible-infrared lifelong learning~\cite{luo2025lifelong,cui2026ckda}, while compatible representation learning further considers continual retrieval without re-encoding historical gallery images~\cite{cui2024learning,cui2025bi}.
Our work focuses on progressively introduced query modalities and decouples backbone adaptation from historical adapter recovery, restoring historical retrieval mappings while preserving the capacity to learn new tasks.

\subsection{Cross-Modal Person Re-Identification}

Cross-modal person re-identification retrieves target individuals using heterogeneous queries, encompassing visible-infrared~\cite{wu2017rgb,nguyen2017person}, text-image~\cite{jiang2023cross}, sketch-photo~\cite{pang2018cross}, and RGB-event matching~\cite{wang2026person}.
To bridge modality gaps, representative methods learn cross-modal identity representations through image translation and feature alignment~\cite{wang2019learning,wang2019rgb}, while unified multi-modal approaches support multiple modalities and their combinations within a single model~\cite{zuo2026reid5o}.
These studies primarily learn matching relationships over a predefined set of modalities.
Our work further investigates the continual expansion of this set, requiring models to learn new modalities using only current-stage data while maintaining retrieval capabilities for historical modalities and compatibility with fixed gallery features.

\section{Task Formulation and MI-ReID Benchmark}
\label{sec:benchmark}

\subsection{Problem Formulation}

In this paper, we introduce \textbf{Modality-Incremental Person Re-Identification (MI-ReID)}, where a model sequentially learns new query modalities while retaining its ability to match queries from previously learned modalities against RGB galleries.
Training proceeds over a dataset sequence $\{\mathcal{D}_t\}_{t=1}^{T}$: stage~$1$ learns RGB-to-RGB retrieval, and each subsequent stage $t>1$ introduces a new query modality $m_t$ paired with RGB images of the same identities.
Following exemplar-free LReID~\cite{pu2021lifelong,xu2024distribution,wen2026prompt}, only the current training set $\mathcal{D}_t$ is accessible at stage $t$, with disjoint identities between training and test splits as well as across stages.
Since the query modality can be directly identified from the acquisition device or data source, the modality label and corresponding task index are known at test time.

\subsection{Benchmark Construction}
We construct \textbf{MI-Bench}, a six-stage benchmark following the sequence \textbf{RGB $\rightarrow$ Near-Infrared (NIR) $\rightarrow$ Event $\rightarrow$ Color-Pencil (CP) $\rightarrow$ Thermal $\rightarrow$ Sketch}, built respectively from MSMT17~\cite{wei2018person}, SYSU-MM01~\cite{wu2017rgb,wu2020rgb}, EvReID~\cite{wang2026person}, ORBench~\cite{zuo2026reid5o}, a combination of RegDB~\cite{nguyen2017person} and RGBNT201~\cite{zheng2021robust}, and MaSk1K~\cite{lin2023beyond}.
Following prior LReID benchmarks~\cite{pu2021lifelong,cui2025dkc}, we cap each stage at 500 training identities; to avoid cross-stage identity leakage, we initialize the RGB stage with MSMT17 and retain only the LLCM-derived subset of ORBench~\cite{zhang2023diverse,zuo2026reid5o}.
In total, MI-Bench comprises 2,404 training identities (97,767 images) and 4,258 test identities (26,400 query and 101,084 gallery images).
Detailed splitting rules are provided in Appendix~\ref{sec:supp_isolation}.

\subsection{Evaluation Protocols}

After the final stage $T$, we evaluate retrieval across all learned tasks $i \in \{1, \dots, T\}$ under two protocols:
\begin{itemize}
    \item \textbf{Standard Protocol (with Re-indexing):} Following standard LReID~\cite{pu2021lifelong,xu2024distribution,cui2025dkc}, the final model encodes both query and gallery images for each task $i$.
    \item \textbf{Re-indexing-Free Protocol (Compatible Retrieval):} Following re-indexing-free LReID~\cite{cui2024learning,cui2025bi}, task-$i$ RGB gallery features are cached after its initial training and remain fixed; the final task-$i$ query pathway retrieves against this unchanged cache.
\end{itemize}
\section{Method}
\label{sec:method}

\begin{figure*}[t]
\centering
\includegraphics[width=0.96\linewidth]{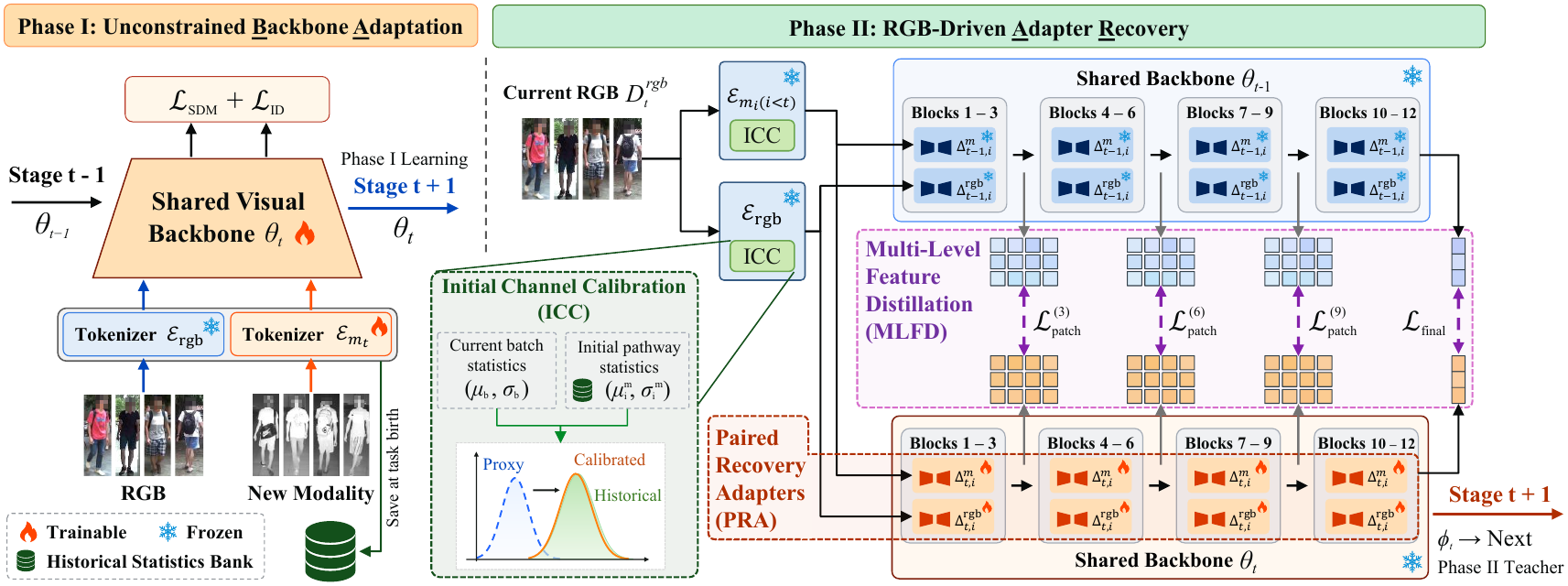}
\caption{\textbf{Overview of BAAR at incremental stage $t$.} \textbf{Phase~I} freely adapts the backbone and current-modality tokenizer to current data. \textbf{Phase~II} freezes the backbone and tokenizers, using current RGB proxies and the previous-stage teacher to train \textbf{Paired Recovery Adapters (PRA)} for historical query and RGB pathways: \textbf{Initial Channel Calibration (ICC)} aligns proxy token statistics with those stored at task birth, while \textbf{Multi-Level Feature Distillation (MLFD)} matches intermediate patch and final retrieval features.}
\label{fig:framework}
\end{figure*}

\subsection{Overview}

We propose BAAR (Backbone Adaptation and Adapter Recovery), which divides each incremental stage into two sequential phases: backbone adaptation and adapter recovery, as illustrated in \cref{fig:framework}.
Phase~I updates the shared backbone and the current modality's tokenizer using current-stage data without historical retention constraints.
Phase~II freezes the backbone and tokenizers, using current-stage RGB images as proxy inputs to train Paired Recovery Adapters (PRA) under the guidance of the previous-stage model to restore historical feature mappings.
The recovery process combines Initial Channel Calibration (ICC) and Multi-Level Feature Distillation (MLFD) for efficient recovery of historical capabilities.


\subsection{Unconstrained Backbone Adaptation}
\label{sec:backbone_adaptation}

To fully adapt to the new modality, Phase~I learns the current task on $\mathcal{D}_t$ without historical retention constraints.
The model consists of modality-specific tokenizers $\mathcal{E}_m$ and a shared Transformer backbone $\mathcal{F}_{\theta_t}$~\cite{zuo2026reid5o} with stage-$t$ parameters $\theta_t$.
For the current task $i=t$, an input image $x$ is encoded into retrieval features as
\begin{equation}
\phi_{t,t}^{m}(x)
= \mathcal{F}_{\theta_t}\!\left(\mathcal{E}_m(x)\right),
\qquad m \in \{m_t, \mathrm{rgb}\},
\label{eq:current_encode}
\end{equation}
where $\phi_{t,i}^{m}$ denotes the encoding function for task $i$ and modality $m$ at stage $t$. 
Inheriting parameters from stage $t-1$, the shared backbone is jointly optimized with the new modality's tokenizer on $\mathcal{D}_t$, whereas each tokenizer is updated only when its modality is first introduced and remains frozen thereafter.

To align RGB and query-modality features, we adopt the commonly used similarity distribution matching loss $\mathcal{L}_{\mathrm{SDM}}$~\cite{jiang2023cross} and the identity classification loss $\mathcal{L}_{\mathrm{ID}}$ averaged over the two branches, yielding the training objective
\begin{equation}
\mathcal{L}_{\mathrm{reid}}
= \mathcal{L}_{\mathrm{SDM}} + \mathcal{L}_{\mathrm{ID}}.
\label{eq:loss_main}
\end{equation}
At the first incremental stage ($t=1$), both branches take RGB images as input.


\subsection{RGB-Driven Adapter Recovery}
\label{sec:task_recovery}

While Phase~I allows the shared backbone to fully adapt to the current task, it also shifts the feature mappings of previous tasks and degrades their retrieval performance.
In Phase~II, we therefore freeze the updated backbone and all tokenizers to preserve current-task capabilities, and restore historical mappings through lightweight task-specific adapters.

\noindent\textbf{Paired Recovery Adapters (PRA).}
Since backbone updates affect both the query and RGB pathways of previous tasks, we equip the two pathways of each historical task $i<t$ with separate LoRA~\cite{hu2021lora} recovery adapters.

Denoting the pathway set for task $i$ by $\mathcal{R}_i=\{m_i,\mathrm{rgb}\}$ (with $\mathcal{R}_i=\{\mathrm{rgb}\}$ for RGB-only tasks), a historical task is encoded as
\begin{equation}
\phi_{t,i}^{m}(x)
= \mathcal{F}_{\theta_t;\Delta_{t,i}^{m}}
  \!\left(\mathcal{E}_m(x)\right),
\qquad m \in \mathcal{R}_i,
\label{eq:hist_encode}
\end{equation}
where $\Delta_{t,i}^{m}$ denotes the adapter parameters for pathway $m$.
Adapters are introduced when a task first requires recovery and inherit the previously recovered parameters at subsequent stages to continuously track backbone shifts.

Since historical data cannot be replayed, Phase~II uses a frozen copy of the previous-stage model as the teacher and current-stage RGB images $\mathcal{D}_t^{\mathrm{rgb}}$ as recovery proxies.
For each historical task $i$, the same batch of RGB images is fed through each pathway $m\in\mathcal{R}_i$ of both the teacher and student models, and we update only the student recovery adapters in $\phi_{t,i}^{m}$ to match the teacher outputs $\phi_{t-1,i}^{m}$, allowing historical pathways to re-adapt to the updated backbone.

\noindent\textbf{Initial Channel Calibration (ICC).} Current-stage RGB proxies differ from historical training data in domain or modality, which can reduce recovery efficiency.
To mitigate this discrepancy, we calibrate proxy features at the tokenizer's patch projection output before they enter the shared backbone, using the channel statistics recorded when each pathway was first learned.

After Phase~I at stage $i$, we store each pathway's patch-projection mean $\bm{\mu}_i^m$ and standard deviation $\bm{\sigma}_i^m$ per channel, computed over all training images and patch positions.
During Phase~II recovery, let $\bm{Z}$ denote the RGB proxy features at the same location, with channel statistics $(\bm{\mu}_b,\bm{\sigma}_b)$ pooled over the current batch and patch positions.
Only during recovery, we apply channel-wise moment matching~\cite{huang2017arbitrary} to all historical pathways of both the teacher and student:
\begin{equation}
\widehat{\bm{Z}}
= \bm{\sigma}_i^m \odot
\frac{\bm{Z}-\bm{\mu}_b}{\bm{\sigma}_b+\epsilon}
+ \bm{\mu}_i^m,
\label{eq:calibration}
\end{equation}
where $\epsilon$ ensures numerical stability and $\odot$ denotes element-wise multiplication, aligning proxy features with the historical mean and scale while preserving spatial variations.

\noindent\textbf{Multi-Level Feature Distillation (MLFD).}
To combine direct output constraints with local structural guidance for efficient recovery, MLFD jointly aligns final retrieval features and intermediate patch features between the teacher and student.
For a proxy image $x\sim\mathcal{D}_t^{\mathrm{rgb}}$, let $\bm{z}_{t,i}^{m}(x)$ and $\bm{z}_{t-1,i}^{m}(x)$ denote the final features of the student and teacher pathways with ICC applied.
Using cosine distance $d(\bm{a},\bm{b})=1-\cos(\bm{a},\bm{b})$, the final-feature distillation loss averaged over proxy images and pathways $m\in\mathcal{R}_i$ is
\begin{equation}
\mathcal{L}_{\mathrm{final}}^{(i)}
= \mathbb{E}_{x,m}
d\big(
\bm{z}_{t,i}^{m}(x),
\bm{z}_{t-1,i}^{m}(x)
\big).
\label{eq:loss_final}
\end{equation}

For intermediate supervision, let $\bm{h}_{t,i,p}^{m,(l)}(x)$ denote the $p$-th patch feature at layer $l$.
Averaging cosine distances over proxy images, pathways, selected layers $l\in\mathcal{S}$, and the $N_p$ patch tokens (excluding CLS) yields
\begin{equation}
\mathcal{L}_{\mathrm{patch}}^{(i)}
= \mathbb{E}_{x,m,l,p}
d\big(
\bm{h}_{t,i,p}^{m,(l)}(x),
\bm{h}_{t-1,i,p}^{m,(l)}(x)
\big).
\label{eq:loss_patch}
\end{equation}

The overall recovery objective is
\begin{equation}
\mathcal{L}_{\mathrm{rec}}^{(i)}
= \mathcal{L}_{\mathrm{final}}^{(i)}
+ \lambda_p \mathcal{L}_{\mathrm{patch}}^{(i)},
\label{eq:loss_rec}
\end{equation}
where $\lambda_p$ weights the intermediate patch distillation.
At each incremental stage, we optimize the recovery adapters of each historical task for $K$ steps using $\mathcal{L}_{\mathrm{rec}}^{(i)}$.


\subsection{Task Routing at Inference}
\label{sec:inference}

In MI-ReID, the query modality identifies task $i$ and selects its query and RGB pathways (\cref{sec:benchmark}).
Under the standard protocol, both queries and galleries are encoded by the final model.
Under the re-indexing-free protocol, recovering the historical query pathway maintains its alignment with the RGB gallery features cached when task $i$ was first learned, enabling retrieval without re-encoding the gallery.

In domain-incremental settings, tasks of the same modality reuse their corresponding tokenizers and follow the same adaptation and recovery pipeline.
However, since test-domain labels are typically unavailable at inference~\cite{pu2021lifelong,cui2025dkc,cui2026ckda}, we soft-route each query by assigning pathway weights based on its distance to each training-domain distribution and fusing the resulting retrieval similarities.

For each training domain $k$, a frozen pretrained CLIP visual encoder~\cite{radford2021learning} extracts normalized reference features $\bm{z}^{\mathrm{ref}}(\cdot)\in\mathbb{R}^{D}$ from its training images. We store their mean $\bm{\mu}_k$ and diagonal variance $\bm{v}_k$, computed separately for each physical modality in cross-modal settings~\cite{cui2026ckda}.

Specifically, given a query $q$, we compute its Gaussian negative log-likelihood under each training domain $k$ (omitting constant terms):
\begin{equation}
d_k(q)=\frac{1}{2}\left[
\bm{r}_k(q)^\top\bm{\Sigma}_k^{-1}\bm{r}_k(q)
+\log\det\bm{\Sigma}_k
\right],
\label{eq:gaussian_routing}
\end{equation}
where $\bm{r}_k(q)=\bm{z}^{\mathrm{ref}}(q)-\bm{\mu}_k$,
$\bm{\Sigma}_k=\operatorname{diag}(\bm{v}_k)+\epsilon_r\bm{I}$,
and $\epsilon_r$ ensures numerical stability.
The routing weights are then obtained via
\begin{equation}
w_k(q)=\operatorname{softmax}_k\left(-d_k(q)/\tau_r\right),
\label{eq:routing_weight}
\end{equation}
where  $\tau_r$ controls the concentration of pathway weights and is shared across domain-incremental benchmarks and both seen- and unseen-domain queries.
The final retrieval score is
\begin{equation}
s(q,g)=\sum_{k=1}^{T}w_k(q)\,s_k(q,g),
\label{eq:dom_retrieval}
\end{equation}
where $s_k(q,g)$ is the cosine similarity between the pathway-$k$ query feature and either the gallery feature re-encoded through pathway $k$ (standard protocol) or the fixed cached feature of $g$ (re-indexing-free protocol).
\clubpenalties 2 10000 0
\begin{table*}[t]
\centering
\caption{MI-Bench results. Per-modality mAP uses the standard protocol. Backbone/pretraining: ViT = ViT-B/16, R50 = ResNet-50, IN = ImageNet. Init./AF: average initial mAP/forgetting (omitted without historical checkpoints). Best/second best: red/blue, excluding the three reference strategies. Bi-C$^2$R failed after stage-3 model fusion; only stage-2 RGB/NIR results are reported.}
\label{tab:mi_main}
\begingroup
\tiny
\definecolor{miBestRed}{RGB}{190,28,36}
\definecolor{miSecondBlue}{RGB}{31,77,166}
\setlength{\tabcolsep}{2.3pt}
\renewcommand{\arraystretch}{1.0}
\resizebox{\textwidth}{!}{%
\begin{tabular}{@{}llrrrrrrrrrrrrr@{}}
\toprule
Method & Backbone & \multicolumn{6}{c}{Per-modality mAP $\uparrow$} & Init. $\uparrow$ & \multicolumn{3}{c}{Standard} & \multicolumn{3}{c}{Re-indexing-free} \\
\cmidrule(lr){3-8}\cmidrule(lr){10-12}\cmidrule(lr){13-15}
 &  & RGB & NIR & Event & CP & Thermal & Sketch & mAP & mAP$\uparrow$ & R@1$\uparrow$ & AF$\downarrow$ & mAP$\uparrow$ & R@1$\uparrow$ & AF$\downarrow$ \\
\midrule
Joint-Train & ViT/CLIP & 61.14 & 58.62 & 51.57 & 65.73 & 68.03 & 38.60 & -- & 57.28 & 63.99 & -- & -- & -- & -- \\
Plain SFT & ViT/CLIP & 22.93 & 37.06 & 11.68 & 37.25 & 42.31 & 40.53 & 57.01 & 31.96 & 41.39 & 30.06 & 31.36 & 34.39 & 30.78 \\
Frozen + LoRA & ViT/CLIP & 61.26 & 48.94 & 3.13 & 62.37 & 46.10 & 29.88 & 41.95 & 41.95 & 46.76 & 0.00 & 41.95 & 46.76 & 0.00 \\
\midrule
LwF~\cite{li2017learning} & ViT/IN & 30.17 & 19.49 & 10.45 & 42.44 & 21.21 & 23.09 & 36.47 & 24.47 & 31.23 & 14.39 & 19.73 & 23.57 & 20.08 \\
iCaRL~\cite{rebuffi2017icarl} & ViT/IN & 34.84 & 35.56 & 25.88 & 51.86 & 42.44 & 25.81 & 37.67 & 36.07 & 43.31 & 1.92 & 21.87 & 24.52 & 18.95 \\
BiC~\cite{wu2019large} & ViT/IN & 40.19 & 35.75 & 26.77 & 54.95 & 32.96 & 22.74 & 35.24 & 35.56 & 40.83 & \textcolor{miSecondBlue}{\textbf{-0.39}} & 31.88 & 35.62 & 4.02 \\
WA~\cite{zhao2020maintaining} & ViT/IN & 40.77 & 35.70 & 28.11 & 54.98 & 33.33 & 22.69 & 35.67 & 35.93 & 41.75 & -0.31 & 33.00 & 37.02 & 3.20 \\
\midrule
TTQK~\cite{xing2024lifelong} & ViT/IN & 36.41 & 33.01 & 26.69 & 49.20 & 33.05 & 24.38 & 38.65 & 33.79 & 38.98 & 5.83 & 31.35 & 33.68 & 8.75 \\
DASK~\cite{xu2025dask} & R50/IN & 10.98 & 23.87 & 6.95 & 27.28 & 24.56 & 19.27 & 29.39 & 18.82 & 24.74 & 12.68 & 15.25 & 15.97 & 16.97 \\
LSTKC++~\cite{xu2025long} & R50/IN & 30.44 & 28.67 & 3.87 & 38.81 & 19.12 & 11.59 & 21.64 & 22.08 & 28.13 & \textcolor{miBestRed}{\underline{\textbf{-0.53}}} & 17.31 & 21.48 & 5.20 \\
DKP++~\cite{zhou2025distribution} & R50/IN & 14.55 & 25.08 & 9.25 & 31.10 & 42.07 & 18.77 & 34.74 & 23.47 & 32.41 & 13.53 & 16.70 & 18.86 & 21.65 \\
CKDA~\cite{cui2026ckda} & ViT/IN & 39.41 & 32.70 & 18.00 & 49.71 & 39.13 & 18.40 & 35.79 & 32.89 & 40.72 & 3.48 & 33.21 & 39.93 & 3.10 \\
PAD~\cite{wen2026prompt} & ViT/CLIP & 30.71 & 26.01 & 8.98 & 40.69 & 35.87 & 31.16 & \textcolor{miSecondBlue}{\textbf{47.63}} & 28.90 & 38.13 & 22.47 & 24.75 & 28.40 & 27.46 \\
VLADR~\cite{xu2026vision} & ViT/CLIP & 36.44 & 39.26 & 22.33 & 47.52 & 39.96 & \textcolor{miSecondBlue}{\textbf{32.37}} & 45.68 & 36.31 & 44.39 & 11.24 & 34.81 & 39.62 & 13.04 \\
DAFC~\cite{liu2026distribution} & ViT/CLIP & 30.10 & 27.80 & 4.24 & 36.37 & 7.77 & 27.92 & 35.29 & 22.37 & 27.64 & 15.51 & 18.25 & 18.55 & 20.45 \\
Bi-C$^2$R~\cite{cui2025bi} & R50/IN & 34.71 & 12.33 & \textit{error} & \textit{error} & \textit{error} & \textit{error} & \textit{error} & \textit{error} & \textit{error} & \textit{error} & \textit{error} & \textit{error} & \textit{error} \\
\midrule
\textbf{BAAR (K=512)} & ViT/CLIP & \textcolor{miSecondBlue}{\textbf{56.93}} & \textcolor{miSecondBlue}{\textbf{57.05}} & \textcolor{miSecondBlue}{\textbf{43.56}} & \textcolor{miBestRed}{\underline{\textbf{64.18}}} & \textcolor{miSecondBlue}{\textbf{69.35}} & \textcolor{miBestRed}{\underline{\textbf{40.53}}} & \textcolor{miBestRed}{\underline{\textbf{57.01}}} & \textcolor{miSecondBlue}{\textbf{55.26}} & \textcolor{miSecondBlue}{\textbf{61.61}} & 2.09 & \textcolor{miSecondBlue}{\textbf{54.86}} & \textcolor{miSecondBlue}{\textbf{60.90}} & \textcolor{miSecondBlue}{\textbf{2.58}} \\
\textbf{BAAR (K=2048)} & ViT/CLIP & \textcolor{miBestRed}{\underline{\textbf{59.73}}} & \textcolor{miBestRed}{\underline{\textbf{57.65}}} & \textcolor{miBestRed}{\underline{\textbf{46.75}}} & \textcolor{miSecondBlue}{\textbf{64.09}} & \textcolor{miBestRed}{\underline{\textbf{69.55}}} & \textcolor{miBestRed}{\underline{\textbf{40.53}}} & \textcolor{miBestRed}{\underline{\textbf{57.01}}} & \textcolor{miBestRed}{\underline{\textbf{56.38}}} & \textcolor{miBestRed}{\underline{\textbf{62.62}}} & 0.75 & \textcolor{miBestRed}{\underline{\textbf{56.21}}} & \textcolor{miBestRed}{\underline{\textbf{62.36}}} & \textcolor{miBestRed}{\underline{\textbf{0.95}}} \\
\bottomrule
\end{tabular}%
}
\endgroup
\end{table*}

\section{Experiment}
\subsection{Datasets and Evaluation Metrics}
\label{sec:datasets}

We evaluate BAAR across five benchmarks.
\textbf{MI-Bench} follows the six-stage sequence and dual protocols defined in \cref{sec:benchmark}.
\textbf{Conventional visible-light LReID} adopts AKA-order1 and AKA-order2~\cite{pu2021lifelong} over five seen domains (Market-1501~\cite{zheng2015scalable}, CUHK-SYSU~\cite{xiao2017joint}, DukeMTMC-reID~\cite{ristani2016performance,zheng2017unlabeled}, MSMT17~\cite{wei2018person}, and CUHK03~\cite{li2014deepreid}), and evaluates cross-domain generalization on seven unseen domains (CUHK01~\cite{li2012human}, CUHK02~\cite{li2013locally}, VIPeR~\cite{gray2007evaluating}, PRID~\cite{hirzer2011person}, i-LIDS~\cite{zheng2009associating}, GRID~\cite{loy2009multi}, and SenseReID~\cite{zhao2017spindle}).
\textbf{Cloth-hybrid LReID (CH-LReID)}~\cite{cui2025dkc} uses two training orders over Market-1501, LTCC~\cite{qian2020long}, PRCC~\cite{yang2019person}, MSMT17, and CUHK03, reporting the mean over seven settings: cloth-consistent and cloth-changing retrieval on LTCC and PRCC, plus standard retrieval on the other three datasets.
\textbf{Visible--infrared LReID (VI-LReID)}~\cite{cui2026ckda} sequentially trains on RegDB~\cite{nguyen2017person}, SYSU-MM01~\cite{wu2017rgb}, LLCM~\cite{zhang2023diverse}, and VCM~\cite{lin2022learning}.
\textbf{Re-indexing-free LReID (RFL-ReID)}~\cite{cui2024learning,cui2025bi} evaluates re-indexing-free retrieval on the visible-light (Order1/Order2) and cloth-hybrid (Order8/Order9) sequences.
Since test-domain labels are unavailable for the existing benchmarks, we adopt the routing strategy in \cref{sec:inference}.
We report mAP and Rank-1 accuracy across all seen and unseen domains.
Initial (Init.) and final performance are averaged across all tasks, measured immediately after each task is first learned and after the final stage, respectively.
Average forgetting (AF) measures the mean decrease from initial to final performance across all tasks except the last.

\begin{figure*}[t]
  \centering
  \includegraphics[width=0.99\textwidth]{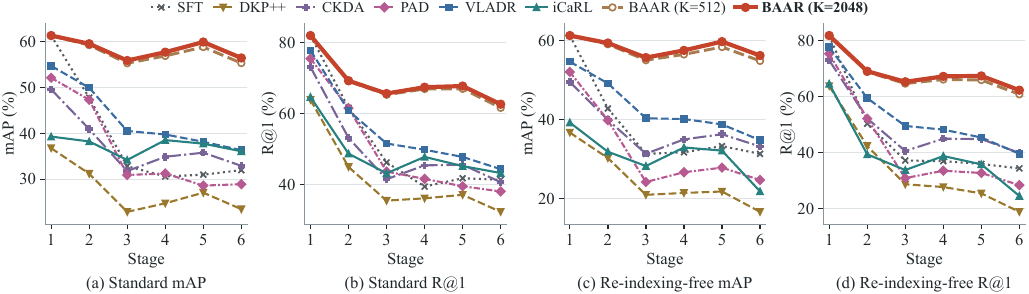}
  \caption{Average retrieval performance across tasks after each incremental stage on MI-Bench. Missing stage-wise results are omitted.}
  \label{fig:mi_stage_trends}
\end{figure*}

\subsection{Implementation Details}
\label{sec:implementation}

We implement BAAR in PyTorch on a single NVIDIA RTX 4090 GPU using a CLIP-pretrained ViT-B/16 backbone~\cite{radford2021learning}. Input images are resized to $384\times128$ and augmented with random horizontal flipping, cropping, and erasing. Both phases use the Adam optimizer with cosine learning-rate decay. In Phase~I, each stage is trained for 30 epochs (at most 50 iterations per epoch) with 128 same-identity image pairs per batch and an SDM~\cite{jiang2023cross} temperature of $0.02$; the base learning rate is set to $10^{-5}$ for the backbone and tokenizers and $5\times10^{-5}$ for the classifier, with a 3-epoch warmup. In Phase~II, LoRA adapters~\cite{hu2021lora} ($r=8, \alpha=2$) are trained for $K\in\{512, 2048\}$ steps per historical task with a batch size of 32, where the learning rate warms up to $10^{-3}$ over 32 steps and decays to $10^{-4}$. For MLFD, intermediate patch features are distilled from Transformer blocks $\mathcal{S} = \{3, 6, 9\}$ with $\lambda_p=1$. For domain-incremental inference, we set the routing temperature to $\tau_r=64$ across all benchmarks.

\begin{figure}[t]
  \centering
  \includegraphics[width=0.99\linewidth]{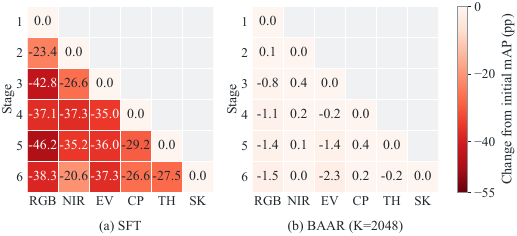}
  \caption{Task-wise mAP changes relative to initial performance across MI-Bench stages.}
  \label{fig:mi_retention}
\end{figure}

\begin{table}[t]
\centering
\caption{Final average mAP on LReID benchmarks under the standard protocol, using the reported backbones. $^{\mathrm{R}}$ denotes replay.}
\label{tab:cross_benchmark}
\begingroup
\scriptsize
\definecolor{crossBest}{RGB}{190,28,36}
\definecolor{crossSecond}{RGB}{31,77,166}
\setlength{\tabcolsep}{1.5pt}
\renewcommand{\arraystretch}{1.0}
\begin{tabular*}{\linewidth}{@{\extracolsep{\fill}}llrrrrr@{}}
\toprule
 & & \multicolumn{2}{c}{AKA} & \multicolumn{2}{c}{CH} & \\
\cmidrule(lr){3-4}\cmidrule(lr){5-6}
Method & Venue & Order1 & Order2 & Order1 & Order2 & VI \\
\midrule
LwF~\cite{li2017learning} & TPAMI '17 & 40.20 & 37.20 & 30.70 & 30.90 & 28.80$^{\mathrm{R}}$ \\
LSTKC~\cite{xu2024lstkc} & AAAI '24 & 50.00 & 49.60 & 38.20 & 36.30 & 30.60 \\
DKP~\cite{xu2024distribution} & CVPR '24 & 51.80 & 51.30 & 41.70 & 40.80 & 28.40 \\
DASK~\cite{xu2025dask} & AAAI '25 & 55.40 & 57.10 & 43.00 & 38.90 & 25.90 \\
\midrule
PAD~\cite{wen2026prompt} & CVPR '26 & 70.70 & 69.30 & -- & -- & -- \\
VIA~\cite{peng2026dynamic} & CVPR '26 & \textcolor{crossSecond}{\textbf{77.70}} & 77.40 & -- & -- & -- \\
VLADR~\cite{xu2026vision} & CVPR '26 & 72.70 & 70.70 & -- & -- & -- \\
AdalReID~\cite{qian2026adalreid} & TPAMI '26 & 76.50 & 75.30 & -- & -- & -- \\
DKC~\cite{cui2025dkc} & CVPR '25 & -- & -- & 44.20 & 43.70 & -- \\
SCORE~\cite{xu2026score} & ECCV '26 & -- & -- & 47.80 & 46.40 & -- \\
CKDA~\cite{cui2026ckda} & AAAI '26 & -- & -- & -- & -- & 36.30 \\
PP-IPG~\cite{luo2025lifelong} & ICMR '25 & -- & -- & -- & -- & 42.80$^{\mathrm{R}}$ \\
\midrule
\textbf{BAAR (K=512)} & -- & 77.61 & \textcolor{crossSecond}{\textbf{77.76}} & \textcolor{crossSecond}{\textbf{66.23}} & \textcolor{crossSecond}{\textbf{66.19}} & \textcolor{crossSecond}{\textbf{53.98}} \\
\textbf{BAAR (K=2048)} & -- & \textcolor{crossBest}{\underline{\textbf{77.77}}} & \textcolor{crossBest}{\underline{\textbf{77.99}}} & \textcolor{crossBest}{\underline{\textbf{66.35}}} & \textcolor{crossBest}{\underline{\textbf{66.61}}} & \textcolor{crossBest}{\underline{\textbf{54.78}}} \\
\bottomrule
\end{tabular*}
\endgroup
\end{table}

\subsection{Main Results on MI-Bench}

BAAR ($K=2048$) reaches 56.38\% / 56.21\% final mAP under the two protocols, exceeding the strongest competing method, CLIP-based VLADR, by 20.07\% / 21.40\% and approaching Joint-Train (57.28\%).
The 0.17\% mAP gap indicates close alignment between recovered queries and their cached galleries.
Reducing the recovery budget to one quarter ($K=512$) incurs only a small performance drop while retaining a substantial lead over competing methods.

\begin{table}[b]
\centering
\caption{Final average mAP on RFL-ReID. Order1/Order2 use the AKA sequences; Order8/Order9 use the CH sequences.}
\label{tab:rfl_benchmark}
\begingroup
\scriptsize
\definecolor{crossBest}{RGB}{190,28,36}
\definecolor{crossSecond}{RGB}{31,77,166}
\setlength{\tabcolsep}{1.5pt}
\renewcommand{\arraystretch}{1.0}
\begin{tabular*}{\linewidth}{@{\extracolsep{\fill}}llrrrr@{}}
\toprule
Method & Venue & Order1 & Order2 & Order8 & Order9 \\
\midrule
LwF~\cite{li2017learning} & TPAMI '17 & 22.60 & 16.90 & -- & -- \\
LSTKC~\cite{xu2024lstkc} & AAAI '24 & 47.10 & 48.50 & 35.80 & 30.40 \\
DKP~\cite{xu2024distribution} & CVPR '24 & 36.90 & 44.40 & -- & -- \\
DASK~\cite{xu2025dask} & AAAI '25 & 46.80 & 52.10 & -- & -- \\
\midrule
C$^2$R~\cite{cui2024learning} & CVPR '24 & 39.50 & 39.70 & -- & -- \\
Bi-C$^2$R~\cite{cui2025bi} & TPAMI '26 & 50.10 & 51.20 & 42.80 & 37.30 \\
URCPD~\cite{zhao2026unified} & AAAI '26 & 65.00 & 54.50 & -- & -- \\
\midrule
\textbf{BAAR (K=512)} & -- & \textcolor{crossSecond}{\textbf{77.93}} & \textcolor{crossSecond}{\textbf{78.02}} & \textcolor{crossSecond}{\textbf{64.36}} & \textcolor{crossSecond}{\textbf{64.74}} \\
\textbf{BAAR (K=2048)} & -- & \textcolor{crossBest}{\underline{\textbf{78.10}}} & \textcolor{crossBest}{\underline{\textbf{78.26}}} & \textcolor{crossBest}{\underline{\textbf{64.79}}} & \textcolor{crossBest}{\underline{\textbf{65.21}}} \\
\bottomrule
\end{tabular*}
\endgroup
\end{table}

\begin{figure}[t]
  \centering
  \includegraphics[width=\linewidth]{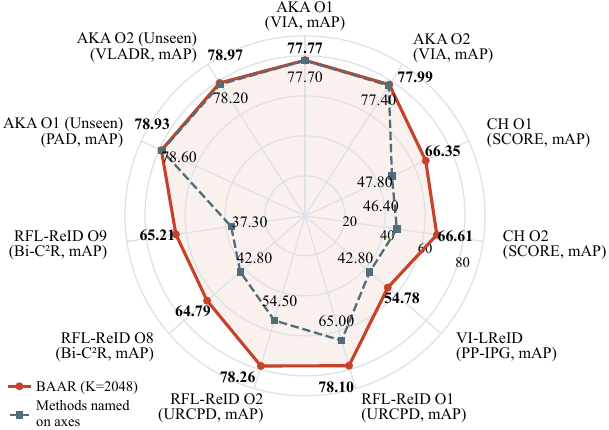}
  \caption{Average mAP across established LReID settings, compared with the strongest baseline named on each axis.}
  \label{fig:cross_benchmark_radar}
\end{figure}

Together, \cref{tab:mi_main} and \cref{fig:mi_stage_trends,fig:mi_retention} show that existing continual methods reach an average initial mAP (Init.\ mAP) of at most 47.63\% (PAD), whereas unconstrained Plain SFT achieves 57.01\% but suffers severe average forgetting (AF) of 30.06\% and 30.78\% under the two protocols.
Keeping the backbone fixed avoids this forgetting at the cost of new-modality adaptation: starting from the same RGB model, Frozen + LoRA learns new tokenizers and independent task adapters, achieving zero AF but only 41.95\% Init.\ mAP.
BAAR uses the same Phase~I checkpoints as Plain SFT and preserves its 57.01\% Init.\ mAP, while subsequent pathway recovery reduces AF to 0.75\% and 0.95\%, combining strong new-modality adaptation with near-zero forgetting.

\subsection{Results on Established LReID Benchmarks}

\begin{table}[t]
\centering
\caption{Recovery pathways and initialization on MI-Bench (\%). A0: Plain SFT; A4: full BAAR.}
\label{tab:recovery_strategy}
\begingroup
\scriptsize
\setlength{\tabcolsep}{2.5pt}
\renewcommand{\arraystretch}{1.0}
\setlength{\arrayrulewidth}{0.3pt}
\begin{tabular*}{\linewidth}{@{\extracolsep{\fill}}cccccccc@{}}
\toprule
\multirow{2}{*}{ID} & \multirow{2}{*}{Recovery} & \multirow{2}{*}{PRA} & \multirow{2}{*}{Inherit.} & \multicolumn{2}{c}{Standard} & \multicolumn{2}{c}{Re-indexing-free} \\
\cmidrule(lr){5-6}\cmidrule(l){7-8}
 & & & & mAP & R1 & mAP & R1 \\
\midrule
A0 & -- & -- & -- & 31.96 & 41.39 & 31.36 & 34.39 \\
A1 & $\checkmark$ & -- & -- & 38.20 & 45.45 & 52.63 & 58.30 \\
A2 & $\checkmark$ & -- & $\checkmark$ & 39.49 & 46.43 & \textbf{54.86} & \textbf{60.90} \\
A3 & $\checkmark$ & $\checkmark$ & -- & 53.48 & 60.20 & 52.63 & 58.30 \\
A4 & $\checkmark$ & $\checkmark$ & $\checkmark$ & \textbf{55.26} & \textbf{61.61} & \textbf{54.86} & \textbf{60.90} \\
\bottomrule
\end{tabular*}
\endgroup
\end{table}

As shown in \cref{tab:cross_benchmark}, BAAR ($K=2048$) achieves 77.77\% / 77.99\% seen-domain mAP under the two AKA orders, slightly exceeding VIA (77.70\% / 77.40\%) with comparable Rank-1 accuracy (85.63\% / 85.68\% vs.\ 86.60\% / 86.20\%).
With the same routing rule, it reaches 78.93\% / 78.97\% average mAP across the seven unseen domains, outperforming PAD (78.60\%) and VLADR (78.20\%).
The gains are more pronounced on CH- and VI-LReID: BAAR exceeds SCORE by 18.55\% and 20.21\% mAP under the two CH orders, and outperforms the replay-based PP-IPG and exemplar-free CKDA by 11.98\% and 18.48\%, respectively, on VI-LReID.
The $K=512$ setting retains most of these gains with one quarter of the recovery updates.

\begin{table}[t]
\centering
\caption{ICC and MLFD on MI-Bench (\%). Final/Patch: final/patch distillation; B3: full BAAR.}
\label{tab:recovery_components}
\begingroup
\scriptsize
\setlength{\tabcolsep}{2.5pt}
\renewcommand{\arraystretch}{1.0}
\setlength{\arrayrulewidth}{0.3pt}
\begin{tabular*}{\linewidth}{@{\extracolsep{\fill}}cccccccc@{}}
\toprule
\multirow{2}{*}{ID} & \multirow{2}{*}{Final} & \multirow{2}{*}{ICC} & \multirow{2}{*}{Patch} & \multicolumn{2}{c}{Standard} & \multicolumn{2}{c}{Re-indexing-free} \\
\cmidrule(lr){5-6}\cmidrule(l){7-8}
 & & & & mAP & R1 & mAP & R1 \\
\midrule
B0 & $\checkmark$ & -- & -- & 53.38 & 59.67 & 52.78 & 58.28 \\
B1 & $\checkmark$ & $\checkmark$ & -- & 53.98 & 60.34 & 53.84 & 59.67 \\
B2 & $\checkmark$ & -- & $\checkmark$ & 54.78 & 61.05 & 54.17 & 59.99 \\
B3 & $\checkmark$ & $\checkmark$ & $\checkmark$ & \textbf{55.26} & \textbf{61.61} & \textbf{54.86} & \textbf{60.90} \\
\bottomrule
\end{tabular*}
\endgroup
\end{table}

In RFL-ReID, recovering historical query pathways maintains their alignment with cached gallery features, enabling compatible retrieval without the dedicated transformations or compatibility constraints used by C$^2$R, Bi-C$^2$R, and URCPD.
As shown in \cref{tab:rfl_benchmark,fig:cross_benchmark_radar}, fixed-gallery retrieval ($K=2048$) slightly exceeds standard retrieval on AKA and remains within 1.56\% mAP on CH. BAAR surpasses URCPD by 13.10\% / 23.76\% on Order1/2 and Bi-C$^2$R by 21.99\% / 27.91\% on Order8 / 9.

\begin{figure}[t]
  \centering
  \includegraphics[width=\linewidth]{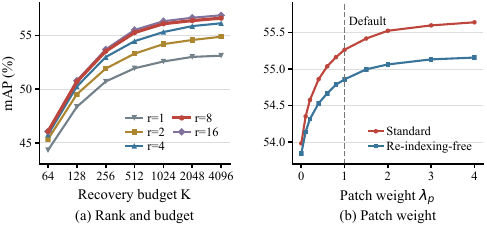}
  \caption{Parameter analysis on MI-Bench: (a) adapter rank $r$ under the standard protocol; (b) patch distillation weight $\lambda_p$.}
  \label{fig:recovery_parameters}
  \label{fig:recovery_rank_budget}
\end{figure}

\subsection{Ablation Studies}

We analyze the core mechanisms of BAAR on MI-Bench using a fixed sequence of Phase~I backbone checkpoints, with $r=8$, $K=512$, full ICC, and $\lambda_p=1$ by default.

\begin{figure}[t]
  \centering
  \includegraphics[width=\linewidth]{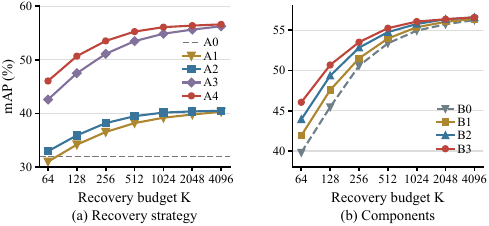}
  \caption{Recovery-budget analysis on MI-Bench (standard protocol): (a) recovery strategies (\cref{tab:recovery_strategy}); (b) components (\cref{tab:recovery_components}).}
  \label{fig:recovery_budget}
\end{figure}

\noindent\textbf{Recovery Pathways and Initialization.}
As shown in \cref{tab:recovery_strategy}, recovering only the query pathway (A1) raises re-indexing-free mAP from 31.36\% (A0) to 52.63\% because fixed historical galleries are directly reused, but reaches only 38.20\% under the standard protocol.
Since standard evaluation re-encodes the gallery with the updated backbone, paired recovery (A1$\to$A3 and A2$\to$A4) is needed to simultaneously calibrate the gallery pathway, boosting standard mAP by 15.28\% and 15.77\% while leaving re-indexing-free performance unchanged.
Furthermore, inheriting previous-stage adapter parameters (A2/A4) continuously tracks progressive backbone shifts rather than fitting historical mappings from scratch, consistently improving alignment under the same budget.

\begin{figure}[t]
  \centering
  \includegraphics[width=\linewidth]{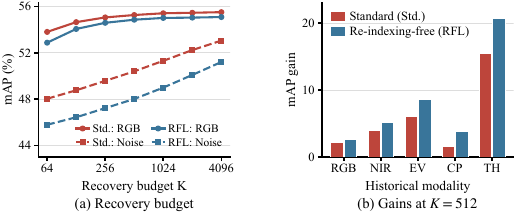}
  \caption{Final-stage RGB/noise recovery on MI-Bench: (a) budgets; (b) per-modality mAP gains (RGB minus noise, $K=512$).}
  \label{fig:rgb_noise}
\end{figure}

\noindent\textbf{ICC, MLFD, and Distillation Weight.}
\cref{tab:recovery_components} shows that both ICC (B1), which mitigates input-level proxy shift, and intermediate patch distillation (B2), which constrains local structural alignment, improve over final-feature distillation alone (B0).
Combining them (B3) yields gains of 1.88\% and 2.08\% mAP over B0 under the two protocols, while \cref{fig:recovery_parameters}(b) shows steady improvements as $\lambda_p$ increases from 0 to 1 before saturating.

\begin{table}[t]
\centering
\caption{Cumulative Phase~II recovery time (all 15 historical-task runs) and final performance on MI-Bench.}
\label{tab:recovery_overhead}
\begingroup
\scriptsize
\setlength{\tabcolsep}{2pt}
\renewcommand{\arraystretch}{1.0}
\begin{tabular*}{\linewidth}{@{\extracolsep{\fill}}lrrrrr@{}}
\toprule
 & & \multicolumn{2}{c}{Standard} & \multicolumn{2}{c}{Re-indexing-free} \\
\cmidrule(lr){3-4}\cmidrule(lr){5-6}
Configuration & Recovery (min) $\downarrow$ & mAP $\uparrow$ & AF $\downarrow$ & mAP $\uparrow$ & AF $\downarrow$ \\
\midrule
Plain SFT & 0 & 31.96 & 30.06 & 31.36 & 30.78 \\
BAAR ($K=512$) & 27.01 & 55.26 & 2.09 & 54.86 & 2.58 \\
BAAR ($K=2048$) & 107.20 & \textbf{56.38} & \textbf{0.75} & \textbf{56.21} & \textbf{0.95} \\
\bottomrule
\end{tabular*}
\endgroup
\end{table}

\noindent\textbf{Recovery Capacity.}
As shown in \cref{fig:recovery_parameters}(a), even rank-$1$ adapters ($K=512$) achieve a standard mAP of 51.94\%, capturing 85.8\% of the gain obtained by $r=8$ over the no-recovery baseline, whereas doubling the rank from 8 to 16 brings less than 0.35\% further improvement.
This suggests that discriminative information remains largely accessible after unconstrained fine-tuning: mitigating forgetting primarily hinges on providing decoupled, task-specific pathways to realign features rather than high-capacity adapters.


\begin{table}[!t]
\centering
\caption{Parameters per query/RGB adapter pair.}
\label{tab:recovery_params}
\begingroup
\scriptsize
\setlength{\tabcolsep}{4pt}
\renewcommand{\arraystretch}{1.0}
\begin{tabular}{@{}cccccc@{}}
\toprule
Rank $r$ & 1 & 2 & 4 & \textbf{8} & 16 \\
\midrule
Params. (M) & 0.295 & 0.590 & 1.180 & \textbf{2.359} & 4.719 \\
\bottomrule
\end{tabular}
\endgroup
\end{table}

\noindent\textbf{Recovery Budget and Optimization Efficiency.}
In \cref{fig:recovery_budget}, increasing $K$ from 64 to 2048 narrows the mAP gap between inherited (A4) and fresh initialization (A3) from 3.47\% to 0.75\%, and that between the full model (B3) and final-only distillation (B0) from 6.25\% to 0.63\%.
Simpler variants approach the full model with enough updates, while inheritance, ICC, and patch supervision accelerate recovery: B3 at $K=512$ (55.26\%) exceeds B0 at $K=1024$ (54.96\%) with half the steps.

\noindent\textbf{Recovery Inputs.}
In \cref{fig:rgb_noise}(a), even random Gaussian noise progressively restores historical performance as $K$ increases, confirming that any shared input can expose teacher--student pathway discrepancies.
However, RGB pedestrian images enable substantially faster recovery and higher final performance across all historical modalities (\cref{fig:rgb_noise}(b)), especially on challenging modalities such as thermal and event data, as shared pedestrian structures more effectively activate task-relevant feature regions.

\subsection{Incremental Overhead Analysis}
\label{sec:overhead}

\cref{tab:recovery_overhead} reports the cumulative Phase~II optimization time across all 15 historical-task recovery runs over the six stages.
$K=512$ requires just 27.01 minutes in total (1.8 minutes per run) to cut average forgetting by over 90\% under both protocols, while increasing the budget to $K=2048$ (7.1 minutes per run) further reduces average forgetting to near-zero levels of 0.75\% and 0.95\%.

At $r=8$, each adapter pair adds 2.36M parameters, or 2.76\% of the shared backbone (\cref{tab:recovery_params}).
The five historical tasks retain 10.62M parameters (12.42\%) in total, with RGB-only recovery using a single adapter.

\clubpenalties 0
\section{Conclusion}


We introduced MI-ReID and the six-stage MI-Bench to study
continual adaptation to new query modalities under standard
and re-indexing-free retrieval protocols.
To reconcile new-modality adaptation with historical retention,
we proposed BAAR, which decouples unconstrained backbone learning
from RGB-driven adapter recovery.
Experiments on MI-Bench and established LReID benchmarks
demonstrate that this separation preserves new-task plasticity
while achieving near-zero forgetting and compatibility with
fixed historical galleries.

\FloatBarrier
\section*{Acknowledgments}

\noindent\textbf{LLM Usage.} The authors used OpenAI ChatGPT and Google Gemini for feedback on manuscript drafts, and OpenAI Codex to refine author-written text, assist with literature searches and citation checks, generate and debug research code, and support experiment execution, result analysis, and visualization.
The authors reviewed the generated code and suggestions they adopted, made the final methodological and experimental decisions, and take full responsibility for this work.

{\raggedright
\bibliography{main}
\bibliographystyle{template/abbrvnat}
}

\clearpage
\appendix
\section*{Appendix}
\startcontents
\printcontents{}{1}{}
\section{Method and Implementation Details}
\label{sec:supp_method}

\subsection{Training and Recovery Pipeline}
\label{sec:supp_pipeline}
\cref{alg:baar_training} summarizes the incremental training and recovery procedure of BAAR across $T$ stages.

\begin{algorithm}[h]
\caption{BAAR Training and Recovery}
\label{alg:baar_training}
\small
\algrenewcommand\algorithmicrequire{\textbf{Input:}}
\algrenewcommand\algorithmicensure{\textbf{Output:}}
\algrenewcommand\algorithmicindent{1em}
\begin{algorithmic}[1]
\Require Tasks $\{\mathcal{D}_t\}_{t=1}^{T}$, backbone $\theta_0$, steps $K$, weight $\lambda_p$
\Ensure Final model $(\theta_T, \{\mathcal{E}_m\}, \{\Delta_{T,i}^m\}_{i=1}^{T-1})$

\State $\mathcal{H} \gets \emptyset$ \Comment{Historical statistics bank}
\For{$t = 1$ \textbf{to} $T$}
    \Statex \vspace{1pt}\hspace{\algorithmicindent}\textbf{Phase I: Backbone Adaptation}
    \State $\theta_t \gets \theta_{t-1}$, and initialize $\mathcal{E}_m$ for unseen $m \in \mathcal{R}_t$
    \State Optimize $\theta_t$ and new $\mathcal{E}_m$ on $\mathcal{D}_t$ via $\mathcal{L}_{\mathrm{reid}}$ (\cref{eq:loss_main})
    \State $\mathcal{H}[t, m] \gets (\boldsymbol{\mu}_t^m, \boldsymbol{\sigma}_t^m)$ on $\mathcal{D}_t^m, \;\forall m \in \mathcal{R}_t$

    \Statex \vspace{2pt}\hspace{\algorithmicindent}\textbf{Phase II: Adapter Recovery}
    \For{$i = 1$ \textbf{to} $t - 1$}
        \State $\Delta_{t,i}^m \gets \left\{\begin{array}{@{}l@{\;\;}l@{}}
            \text{LoRA }(\Delta W = 0), & i = t - 1 \\
            \Delta_{t-1,i}^m, & i < t - 1
        \end{array}\right., \;\forall m \in \mathcal{R}_i$
        \For{$k = 1$ \textbf{to} $K$}
            \State Sample RGB proxy batch $\mathcal{B} \subset \mathcal{D}_t^{\mathrm{rgb}}$
            \State Encode $\mathcal{B}$ via $\phi_{t-1,i}^m, \phi_{t,i}^m$ with $\mathcal{H}[i,m]$ (\cref{eq:calibration})
            \State $\mathcal{L}_{\mathrm{rec}}^{(i)} \gets \mathcal{L}_{\mathrm{final}}^{(i)} + \lambda_p \mathcal{L}_{\mathrm{patch}}^{(i)}$ (\cref{eq:loss_final,eq:loss_patch,eq:loss_rec})
            \State Update $\{\Delta_{t,i}^m\}_{m \in \mathcal{R}_i}$ using $\nabla_{\Delta} \mathcal{L}_{\mathrm{rec}}^{(i)}$
        \EndFor
    \EndFor
\EndFor
\State \Return $(\theta_T, \{\mathcal{E}_m\}, \{\Delta_{T,i}^m\}_{i=1}^{T-1})$
\end{algorithmic}
\end{algorithm}

\subsection{Architecture and Storage Overhead}
\label{sec:supp_arch}

BAAR adopts a CLIP-pretrained ViT-B/16 backbone ($d = 768$, $12$ blocks).
Each modality-specific tokenizer $\mathcal{E}_m$ comprises a $16 \times 16$ non-overlapping patch projection, a learnable CLS token, positional embeddings, and a pre-backbone LayerNorm.
When modality $m$ is first introduced, its tokenizer is initialized from the original pretrained CLIP visual stem.
All images are converted to 3-channel RGB format and resized to $384 \times 128$ ($N_p = 192$ patch tokens), with grayscale images replicated across channels and color encodings preserved.

In Phase~II, LoRA modules ($r = 8, \alpha = 2$)~\cite{hu2021lora} are attached to the QKV projection, output projection, and both MLP linear layers in all $12$ Transformer blocks ($48$ modules per pathway), with Kaiming-uniform initialization for down-projections and zero initialization for up-projections.
For Initial Channel Calibration (ICC, $\epsilon = 10^{-6}$), storing $\boldsymbol{\mu}_i^m, \boldsymbol{\sigma}_i^m \in \mathbb{R}^{768}$ in FP32 requires only $6\text{ KiB}$ ($2 \times 768 \times 4\text{ bytes}$) per pathway.
Across all six MI-Bench stages ($1$ RGB pathway at Stage~1 plus $5 \times 2$ cross-modal pathways at Stages~2--6, totaling $11$ pathways), the historical statistics bank occupies $66\text{ KiB}$ in total.
For domain-incremental routing ($\epsilon_r = 10^{-4}$), the frozen CLIP visual encoder extracts projected features of dimension $D = 512$.
Storing their mean and diagonal variance in FP32 requires $4\text{ KiB}$ per domain per modality.

\begin{figure*}[t]
    \centering
    \includegraphics[width=.99\textwidth]{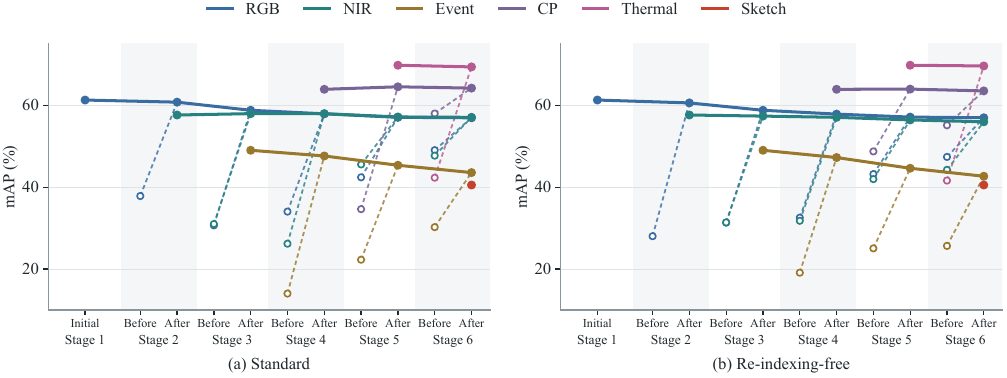}
    \caption{Per-task mAP across MI-Bench at $K=512$.
    Hollow markers denote post-Phase-I performance before the current recovery round,
    retaining inherited adapters for earlier historical tasks.
    Filled markers denote initial or post-recovery performance.}
    \label{fig:suppB_recovery}
\end{figure*}

\subsection{Baseline Implementations on MI-Bench}
\label{sec:supp_baselines}
All MI-Bench baselines use the same fixed training, query, and gallery lists.
For LReID baselines, we retain the backbones, initialization, and continual learning mechanisms of the adopted implementations, whereas general class-incremental methods (LwF~\cite{li2017learning}, iCaRL~\cite{rebuffi2017icarl}, BiC~\cite{wu2019large}, and WA~\cite{zhao2020maintaining}) are implemented on the shared ViT architecture of TTQK~\cite{xing2024lifelong}. 
At each stage, each baseline trains on current RGB and query-modality images with shared identity labels, using its native input handling, sampling strategy, and training objectives.

\noindent\textbf{Exemplar memory budget.} 
We include iCaRL, BiC, WA, and TTQK as memory-assisted baselines, sharing a fixed maximum budget of $M = 6{,}624$ exemplar images.
iCaRL and WA allocate up to $\lfloor M / N_{\mathrm{seen}} \rfloor$ images per seen identity.
Before Stage~6, the $1{,}906$ historical identities contribute $3$ images each, giving $5{,}718$ replay images for either method.
At the same point, BiC uses the full $6{,}624$-image budget, including its bias-correction validation split, and TTQK stores $4{,}400$ historical images under its native selection rule.

\noindent\textbf{Failure case of Bi-C$^2$R.} 
In Bi-C$^2$R~\cite{cui2025bi}, unconstrained post-stage parameter fusion after Stage~3 (Event) produces a negative fusion coefficient ($-0.2661$), driving several BatchNorm running variances negative and resulting in non-finite (\texttt{NaN}) feature outputs. Consequently, only its valid Stage-2 results are reported in \cref{tab:mi_main} of the main paper.

\section{Further Analyses and Visualizations}
\label{sec:supp_additional_analysis}

\subsection{Repeated Recovery with RGB Proxies}
\label{sec:supp_rgb_recovery}

\cref{fig:suppB_recovery} tracks historical-task retrieval before and after recovery across all six stages ($K=512$).
Unconstrained backbone updates repeatedly depress historical retrieval accuracy (\emph{Before}), whereas Phase~II adapter recovery consistently restores it (\emph{After}) using only current-stage RGB proxies.
For instance, Event standard mAP drops to $14.0\%$ after CP adaptation and $22.3\%$ after Thermal adaptation, then rebounds to $47.6\%$ and $45.3\%$ after recovery.
Parallel rebounds under re-indexing-free retrieval ($19.1\% \to 47.2\%$ and $25.1\% \to 44.6\%$) show that recovery re-aligns queries with each task's initial gallery space, rather than merely co-shifting re-encoded query--gallery pairs.

Because each round distills from the frozen previous-stage model, small approximation errors can accumulate across stages at a limited budget.
In \cref{fig:suppB_recovery}(a), post-recovery accuracy remains nearly flat on NIR, CP, and Thermal, while RGB and Event gradually decline.
Event drops from $49.0\%$ to $47.6\%$, $45.3\%$, and $43.6\%$ standard mAP across its three recovery rounds at $K=512$.
Increasing the recovery budget to $K=2048$ lifts Event's final score to $46.75\%$ (\cref{tab:mi_main}), reducing this accumulated drift without altering Phase~I training.

\begin{figure*}[t]
\centering
\includegraphics[width=.83\textwidth]{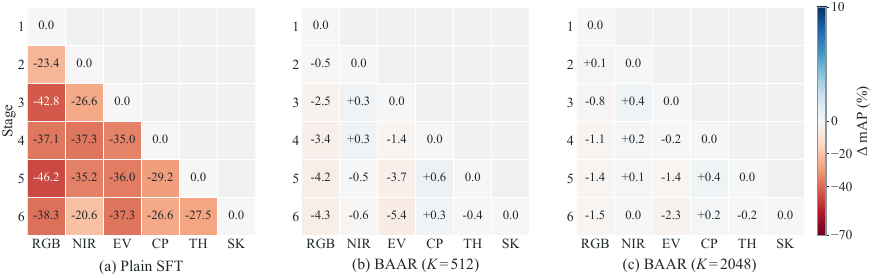}
\caption{Changes in standard mAP on MI-Bench from each method's first-learned score (\%). EV, TH, and SK denote Event, Thermal, and Sketch, respectively.}
\label{fig:suppB_retention_mi}
\end{figure*}

\begin{figure*}[t]
\centering
\includegraphics[width=.8\textwidth]{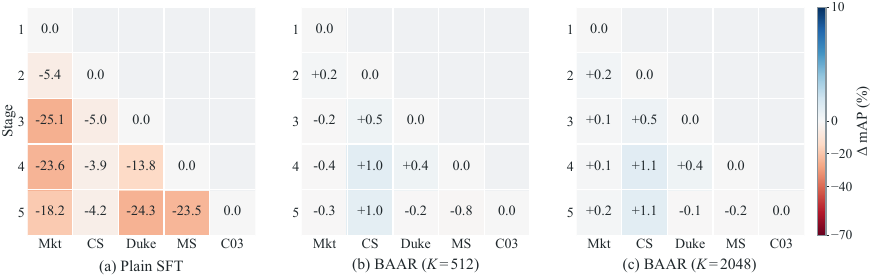}
\caption{Changes in standard mAP on AKA Order 1 from each method's first-learned score (\%). Mkt, CS, Duke, MS, and C03 denote Market-1501, CUHK-SYSU, DukeMTMC-reID, MSMT17, and CUHK03, respectively.}
\label{fig:suppB_retention_aka_o1}
\end{figure*}

\subsection{Stage-Wise Retention}
\label{sec:supp_benchmark_recovery}

\begin{figure*}[t]
\centering
\includegraphics[width=.968\textwidth]{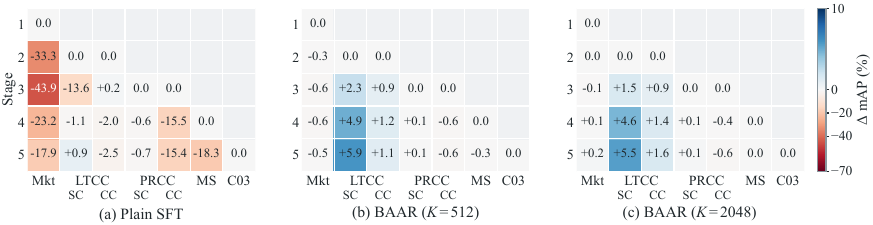}
\caption{Changes in standard mAP on CH-LReID Order 1 from each method's first-learned score (\%). Mkt, MS, and C03 denote Market-1501, MSMT17, and CUHK03, respectively.}
\label{fig:suppB_retention_ch_o1}
\end{figure*}

\begin{figure}[t]
\centering
\includegraphics[width=.99\linewidth]{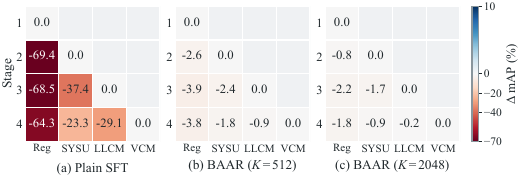}
\caption{Changes in standard mAP on VI-LReID from each method's first-learned score (\%). Reg denotes RegDB.}
\label{fig:suppB_retention_lvi}
\end{figure}

We compare recovery budgets on MI-Bench and examine whether historical retention extends to AKA, CH-LReID, and VI-LReID.
All experiments use CLIP ViT-B/16 and standard retrieval, with Plain SFT and both BAAR budgets sharing the same Phase~I training trajectories.
On AKA, CH-LReID, and VI-LReID, BAAR applies soft routing over all available pathways at each stage, including the first evaluation of a newly learned task.
Each method's changes are measured from its own score at task arrival.
\cref{fig:suppB_retention_mi,fig:suppB_retention_aka_o1,fig:suppB_retention_ch_o1,fig:suppB_retention_lvi} show the default MI-Bench order, AKA Order~1, CH-LReID Order~1, and the four-stage VI-LReID sequence.
Rows index learning stages, with task columns in arrival order and separate SC and CC columns for CH-LReID.

The matrices reveal consistent retention gains across these settings.
On AKA, Plain SFT loses 18.2\% and 24.3\% on Market-1501 and DukeMTMC-reID by the final stage, whereas BAAR ($K=512$) limits these decreases to 0.3\% and 0.2\%.
On CH-LReID, the final PRCC cloth-changing mAP decreases by 15.4\% under Plain SFT, compared with 0.6\% under either recovery budget.
These gains persist through soft-routed inference, showing that recovered historical pathways remain useful for retrieval as new domains and clothing conditions are introduced.

Increasing the recovery budget further reduces persistent residual errors.
On MI-Bench, raising $K$ from $512$ to $2048$ reduces the final RGB mAP decrease from 4.3\% to 1.5\%.
On VI-LReID, the corresponding RegDB decrease shrinks from 3.8\% to 1.8\%, while the SYSU-MM01 and LLCM decreases shrink from 1.8\% and 0.9\% to 0.9\% and 0.2\%.
Most tasks on AKA and CH-LReID already remain close to or above their initial performance at $K=512$, leaving smaller residuals for additional optimization to correct.
Together, these matched-trajectory comparisons show that a modest budget preserves most historical performance, while additional recovery steps reduce the errors that persist across successive stages.

\subsection{Recovery and Joint Training}
\label{sec:supp_backbone_control}

We compare BAAR with Plain SFT and offline Joint-Train to assess the contribution of recovery and its proximity to joint training.
Using the same Phase~I checkpoints as Plain SFT, BAAR ($K=2048$) raises final mean mAP on VI-LReID from 26.46\% to 54.78\% (\cref{sup:tab:vi}).
Recovery similarly yields standard mAP gains of 9.10\% / 18.85\% on the two CH-LReID orders (\cref{sup:tab:ch}) and 12.44\% / 12.06\% on AKA (\cref{sup:tab:aka_seen}).
On CH-LReID, it also narrows Plain SFT's cross-order gaps from 9.49\% / 17.63\% to 0.26\% / 0.42\% under standard and re-indexing-free retrieval, respectively (\cref{sup:tab:ch,sup:tab:ch_compatible}), showing consistent retention across training orders.

Domain-incremental inference fuses all task pathways for BAAR while evaluating Plain SFT on the final backbone alone.
Recovered historical pathways can therefore also improve final-task retrieval, raising VCM mAP from 31.15\% to 34.32\% on VI-LReID (\cref{sup:tab:vi}).

Offline Joint-Train pools the task training splits and trains for 30 full epochs using the same CLIP ViT-B/16 backbone and $\mathcal{L}_{\mathrm{reid}}$ objective.
In mean mAP, BAAR nearly matches this reference on CH-LReID (66.35\% / 66.61\% vs.\ 66.60\%) and VI-LReID (54.78\% vs.\ 55.71\%).
On AKA, it reaches 77.77\% / 77.99\% vs.\ 80.12\%.

\subsection{Routing Strategy and Temperature Sensitivity}
\label{sec:supp_routing}

We evaluate routing strategies on seen and unseen domains of both AKA orders, using fixed BAAR ($K=2048$) checkpoints under standard retrieval.
Hard selects the pathway with the smallest query-to-domain distance, Uniform averages all pathway scores, and Soft assigns query-dependent weights controlled by $\tau_r$.

\begin{table}[t]
\centering
\caption{Routing strategies on AKA ($K=2048$, standard retrieval, \%).}
\label{tab:supp_routing_strategies}
\begingroup
\scriptsize
\definecolor{suppBest}{RGB}{190,28,36}
\definecolor{suppSecond}{RGB}{31,77,166}
\setlength{\tabcolsep}{1.5pt}
\renewcommand{\arraystretch}{1.0}
\begin{tabular*}{\linewidth}{@{\extracolsep{\fill}}lrrrrrrrr@{}}
\toprule
\multirow{3}{*}{Routing} & \multicolumn{4}{c}{Order 1} & \multicolumn{4}{c}{Order 2} \\
\cmidrule(lr){2-5}\cmidrule(lr){6-9}
& \multicolumn{2}{c}{Seen} & \multicolumn{2}{c}{Unseen} & \multicolumn{2}{c}{Seen} & \multicolumn{2}{c}{Unseen} \\
\cmidrule(lr){2-3}\cmidrule(lr){4-5}\cmidrule(lr){6-7}\cmidrule(lr){8-9}
& $\mathrm{mAP}{\uparrow}$ & $\mathrm{R}@1{\uparrow}$ & $\mathrm{mAP}{\uparrow}$ & $\mathrm{R}@1{\uparrow}$ & $\mathrm{mAP}{\uparrow}$ & $\mathrm{R}@1{\uparrow}$ & $\mathrm{mAP}{\uparrow}$ & $\mathrm{R}@1{\uparrow}$ \\
\midrule
Hard & \textcolor{suppBest}{\underline{\textbf{78.36}}} & \textcolor{suppBest}{\underline{\textbf{86.24}}} & 72.89 & 66.34 & \textcolor{suppBest}{\underline{\textbf{78.25}}} & \textcolor{suppBest}{\underline{\textbf{86.02}}} & 72.12 & 65.47 \\
Uniform & 70.30 & 80.08 & \textcolor{suppSecond}{\textbf{78.53}} & \textcolor{suppSecond}{\textbf{72.36}} & 71.18 & 80.83 & \textcolor{suppBest}{\underline{\textbf{79.05}}} & \textcolor{suppSecond}{\textbf{72.94}} \\
Soft ($\tau_r=64$) & \textcolor{suppSecond}{\textbf{77.77}} & \textcolor{suppSecond}{\textbf{85.63}} & \textcolor{suppBest}{\underline{\textbf{78.93}}} & \textcolor{suppBest}{\underline{\textbf{73.07}}} & \textcolor{suppSecond}{\textbf{77.99}} & \textcolor{suppSecond}{\textbf{85.68}} & \textcolor{suppSecond}{\textbf{78.97}} & \textcolor{suppBest}{\underline{\textbf{73.14}}} \\
\bottomrule
\end{tabular*}
\endgroup
\end{table}

\begin{figure}[t]
    \centering
    \includegraphics[width=\linewidth]{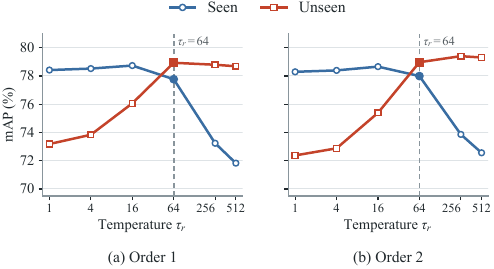}
    \caption{Routing-temperature sensitivity on AKA ($K=2048$).
    The vertical lines mark $\tau_r=64$, used in the main paper.}
    \label{fig:suppB_routing_temperature}
\end{figure}

\begin{table*}[t]
\centering
\caption{Final per-task MI-Bench results under default and reverse modality orders (\%, CLIP ViT-B/16).
Init. is the six-task mean initial mAP. Mean averages final mAP/Rank-1 over six tasks.
AF averages initial-to-final mAP decreases over the five historical tasks.}
\label{tab:suppB_order}
\label{tab:suppB_order_details}
\begingroup
\scriptsize
\setlength{\tabcolsep}{1.8pt}
\renewcommand{\arraystretch}{1.0}
\begin{tabular*}{\textwidth}{@{\extracolsep{\fill}}lrrrrrrrrrrrrrrrr@{}}
\toprule
\multicolumn{17}{l}{\textit{Default: RGB $\to$ NIR $\to$ Event $\to$ CP $\to$ Thermal $\to$ Sketch}} \\
Method & \multicolumn{2}{c}{RGB} & \multicolumn{2}{c}{NIR} & \multicolumn{2}{c}{Event} & \multicolumn{2}{c}{CP} & \multicolumn{2}{c}{Thermal} & \multicolumn{2}{c}{Sketch} & Init. & \multicolumn{2}{c}{Mean} & AF \\
\cmidrule(lr){2-3}\cmidrule(lr){4-5}\cmidrule(lr){6-7}\cmidrule(lr){8-9}\cmidrule(lr){10-11}\cmidrule(lr){12-13}\cmidrule(lr){15-16}
 & $\mathrm{mAP}{\uparrow}$ & $\mathrm{R}@1{\uparrow}$ & $\mathrm{mAP}{\uparrow}$ & $\mathrm{R}@1{\uparrow}$ & $\mathrm{mAP}{\uparrow}$ & $\mathrm{R}@1{\uparrow}$ & $\mathrm{mAP}{\uparrow}$ & $\mathrm{R}@1{\uparrow}$ & $\mathrm{mAP}{\uparrow}$ & $\mathrm{R}@1{\uparrow}$ & $\mathrm{mAP}{\uparrow}$ & $\mathrm{R}@1{\uparrow}$ & $\mathrm{mAP}{\uparrow}$ & $\mathrm{mAP}{\uparrow}$ & $\mathrm{R}@1{\uparrow}$ & $\mathrm{mAP}{\downarrow}$ \\
\midrule
\multicolumn{17}{l}{\textit{Standard}} \\
Plain SFT & 22.93 & 54.17 & 37.06 & 36.70 & 11.68 & 15.53 & 37.25 & 58.12 & 42.31 & 45.20 & 40.53 & 38.65 & 57.01 & 31.96 & 41.39 & 30.06 \\
BAAR ($K=512$) & 56.93 & 78.77 & 57.05 & 55.67 & 43.56 & 52.05 & 64.18 & 74.97 & 69.35 & 69.58 & 40.53 & 38.65 & 57.01 & 55.26 & 61.61 & 2.09 \\
BAAR ($K=2048$) & 59.73 & 80.66 & 57.65 & 56.12 & 46.75 & 56.10 & 64.09 & 74.44 & 69.55 & 69.77 & 40.53 & 38.65 & 57.01 & 56.38 & 62.62 & 0.75 \\
\addlinespace[3pt]
\multicolumn{17}{l}{\textit{Re-indexing-free}} \\
Plain SFT & 15.36 & 26.55 & 33.03 & 30.10 & 14.25 & 14.98 & 43.35 & 55.32 & 41.61 & 40.73 & 40.53 & 38.65 & 57.01 & 31.36 & 34.39 & 30.78 \\
BAAR ($K=512$) & 56.94 & 77.90 & 55.95 & 54.32 & 42.66 & 50.41 & 63.49 & 73.85 & 69.58 & 70.25 & 40.53 & 38.65 & 57.01 & 54.86 & 60.90 & 2.58 \\
BAAR ($K=2048$) & 59.75 & 80.38 & 57.56 & 56.39 & 46.15 & 54.51 & 63.73 & 74.09 & 69.56 & 70.13 & 40.53 & 38.65 & 57.01 & 56.21 & 62.36 & 0.95 \\
\midrule
\multicolumn{17}{l}{\textit{Reverse: RGB $\to$ Sketch $\to$ Thermal $\to$ CP $\to$ Event $\to$ NIR}} \\
Method & \multicolumn{2}{c}{RGB} & \multicolumn{2}{c}{Sketch} & \multicolumn{2}{c}{Thermal} & \multicolumn{2}{c}{CP} & \multicolumn{2}{c}{Event} & \multicolumn{2}{c}{NIR} & Init. & \multicolumn{2}{c}{Mean} & AF \\
\cmidrule(lr){2-3}\cmidrule(lr){4-5}\cmidrule(lr){6-7}\cmidrule(lr){8-9}\cmidrule(lr){10-11}\cmidrule(lr){12-13}\cmidrule(lr){15-16}
 & $\mathrm{mAP}{\uparrow}$ & $\mathrm{R}@1{\uparrow}$ & $\mathrm{mAP}{\uparrow}$ & $\mathrm{R}@1{\uparrow}$ & $\mathrm{mAP}{\uparrow}$ & $\mathrm{R}@1{\uparrow}$ & $\mathrm{mAP}{\uparrow}$ & $\mathrm{R}@1{\uparrow}$ & $\mathrm{mAP}{\uparrow}$ & $\mathrm{R}@1{\uparrow}$ & $\mathrm{mAP}{\uparrow}$ & $\mathrm{R}@1{\uparrow}$ & $\mathrm{mAP}{\uparrow}$ & $\mathrm{mAP}{\uparrow}$ & $\mathrm{R}@1{\uparrow}$ & $\mathrm{mAP}{\downarrow}$ \\
\midrule
\multicolumn{17}{l}{\textit{Standard}} \\
Plain SFT & 28.53 & 57.79 & 12.89 & 10.13 & 9.16 & 9.48 & 35.99 & 54.97 & 14.10 & 17.71 & 56.43 & 55.61 & 56.95 & 26.18 & 34.28 & 36.92 \\
BAAR ($K=512$) & 57.75 & 79.42 & 39.00 & 37.26 & 59.38 & 60.96 & 62.09 & 72.68 & 46.49 & 54.84 & 56.43 & 55.61 & 56.95 & 53.52 & 60.13 & 4.11 \\
BAAR ($K=2048$) & 59.75 & 80.58 & 40.74 & 39.41 & 67.68 & 71.87 & 63.10 & 74.23 & 46.79 & 55.66 & 56.43 & 55.61 & 56.95 & 55.75 & 62.89 & 1.44 \\
\addlinespace[3pt]
\multicolumn{17}{l}{\textit{Re-indexing-free}} \\
Plain SFT & 16.96 & 29.10 & 16.92 & 12.74 & 9.15 & 6.99 & 34.24 & 40.92 & 20.88 & 23.29 & 56.43 & 55.61 & 56.95 & 25.76 & 28.11 & 37.42 \\
BAAR ($K=512$) & 57.49 & 78.12 & 37.43 & 34.39 & 60.32 & 63.10 & 60.60 & 70.11 & 46.56 & 55.00 & 56.43 & 55.61 & 56.95 & 53.14 & 59.39 & 4.57 \\
BAAR ($K=2048$) & 59.57 & 80.02 & 39.54 & 37.43 & 68.14 & 71.67 & 62.71 & 73.56 & 46.95 & 56.10 & 56.43 & 55.61 & 56.95 & 55.56 & 62.40 & 1.67 \\
\bottomrule
\end{tabular*}
\endgroup
\end{table*}

Compared with Hard routing, Soft ($\tau_r=64$) reduces seen-domain mAP by only 0.59\% / 0.26\% while improving unseen-domain mAP by 6.04\% / 6.85\% across the two orders (\cref{tab:supp_routing_strategies}).
An unseen domain has no directly corresponding training pathway, so combining pathways allows retrieval to draw on capabilities learned from different domains.
Uniform also performs well on unseen domains, but reduces seen-domain accuracy by diluting the contribution of pathways better matched to each query.

\cref{fig:suppB_routing_temperature} shows how temperature controls this balance.
Low temperatures concentrate weights on a few pathways, favoring seen-domain retrieval, while higher temperatures broaden fusion and improve unseen-domain performance.
Increasing the temperature from $64$ to $256$ changes unseen-domain mAP by only -0.14\% / +0.43\%, while reducing seen-domain mAP by 4.53\% / 4.13\%.
The shared setting $\tau_r=64$ therefore balances domain specialization and cross-domain complementarity under both AKA orders.

\subsection{Sensitivity to Modality Order}
\label{sec:supp_modality_order}

\begin{figure}[t]
    \centering
    \includegraphics[width=.99\linewidth]{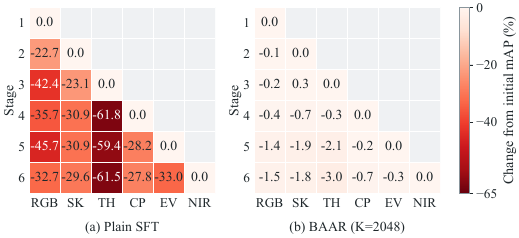}
    \caption{Task-wise standard mAP changes relative to initial performance across stages under the reverse modality order.}
    \label{fig:suppB_order_retention}
\end{figure}

We reverse the arrival order of the five non-RGB modalities while keeping Stage~1 (RGB) fixed, yielding RGB $\to$ Sketch $\to$ Thermal $\to$ CP $\to$ Event $\to$ NIR under identical splits, random seed, and training hyperparameters. 
Both recovery budgets ($K \in \{512, 2048\}$) run independently from the same reverse-order Phase~I checkpoints, which directly serve as the unrecovered Plain SFT baseline.

As shown in \cref{tab:suppB_order}, reversing the sequence leaves average initial plasticity virtually unchanged ($56.95\%$ vs.\ $57.01\%$ Init.\ mAP), but moves Sketch and Thermal to Stages~2 and~3, where they undergo four and three subsequent updates compared with zero and one in the default order.
Plain SFT's AF increases from 30.06\% / 30.78\% to 36.92\% / 37.42\% under standard/re-indexing-free retrieval, while BAAR ($K=2048$) limits AF to 1.44\% / 1.67\%.

The stage-wise trajectories in \cref{fig:suppB_order_retention} show particularly severe interference on Thermal, which loses 61.8\% standard mAP after the first subsequent CP update in Plain SFT, whereas BAAR ($K=2048$) keeps Thermal within 3.0\% of its initial $70.63\%$ across all subsequent stages.
Raising the budget from $K=512$ to $K=2048$ improves Thermal by 8.30\% ($59.38\% \to 67.68\%$), compared with 1.74\% on Sketch ($39.00\% \to 40.74\%$), even though Sketch undergoes four subsequent recovery rounds and Thermal only three.
Combined with the severe Thermal drop after CP adaptation, this contrast indicates that recovery budget demand depends on the strength of backbone drift, beyond the number of subsequent updates.
The larger budget compensates more fully for this interference, narrowing the overall default--reverse final mAP gaps from 1.74\% / 1.72\% to 0.63\% / 0.65\% under the two protocols.

\subsection{Feature and Retrieval Visualizations}
\label{sec:supp_qualitative}

\begin{figure*}[t]
    \centering
    \includegraphics[width=\textwidth]{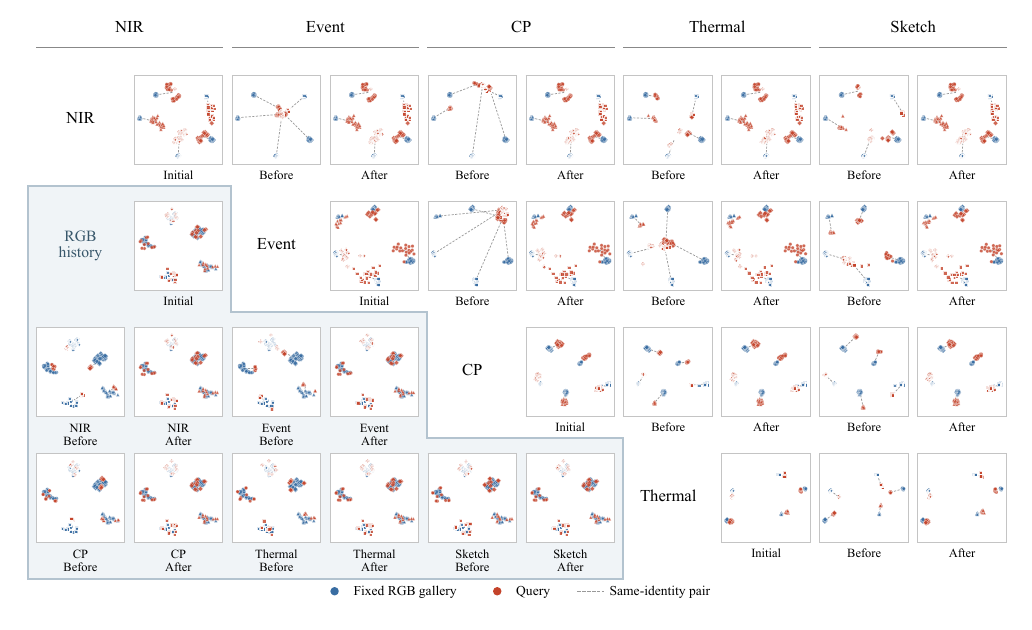}
    \caption{Historical feature evolution ($K=512$).
    Blue/red denote fixed initial RGB gallery/current query features.
    Shapes distinguish five identities per task. Dashed lines connect matching
    centers in each task's joint t-SNE embedding. Initial denotes task birth.
    Before/After denote states before/after current-stage recovery.}
    \label{fig:suppB_features}
\end{figure*}

\begin{figure*}[t]
    \centering
    \includegraphics[width=.90\textwidth]{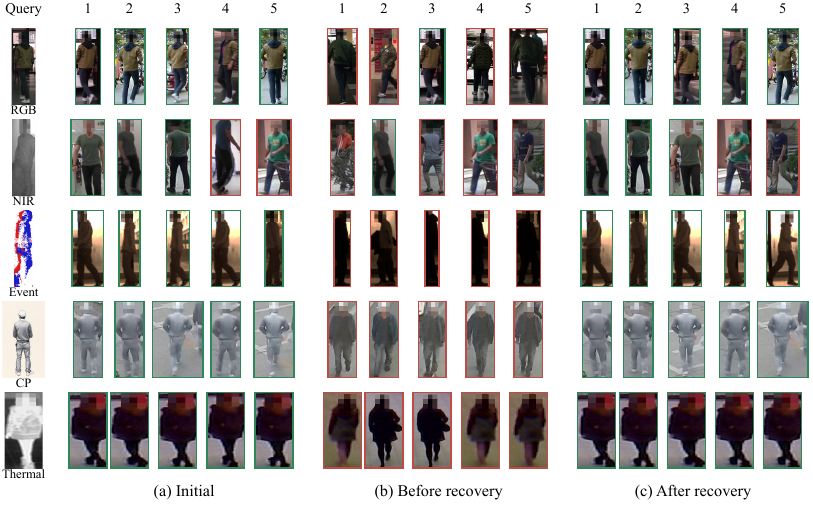}
    \caption{Qualitative top-5 re-indexing-free retrieval at the final Sketch stage ($K=512$).
    Panels compare each task's initial model with the final model before and after recovery,
    using the same query and fixed gallery. Green/red borders indicate correct/incorrect identities.}
    \label{fig:suppB_retrieval}
\end{figure*}

\noindent\textbf{Feature-space evolution.}
\cref{fig:suppB_features} tracks historical queries against their initial RGB galleries ($K=512$).
The upper grid follows historical-task rows and learning-stage columns, while the lower-left shaded inset arranges the $11$ states of Stage-1 RGB in temporal order using its own panel labels.
To compare recovery states in a common coordinate system, we jointly embed all query states and one copy of the initial gallery for each task, using a single fit of 50-D PCA followed by t-SNE (perplexity 30, $1{,}500$ iterations).
The panels for that task therefore share the same gallery coordinates and axis limits.
Before recovery, backbone updates shift or collapse historical query clusters away from their matching gallery centers. Phase~II brings them back toward their gallery anchors.

\noindent\textbf{Qualitative retrieval examples.}
\cref{fig:suppB_retrieval} shows top-5 re-indexing-free retrieval for the five historical tasks at the final Sketch stage ($K=512$), using fixed initial galleries (SYSU-MM01 single-shot trial~1 for NIR and full galleries otherwise).
All five illustrated queries match at Rank-1 initially. Before final-stage recovery, the first true matches fall to ranks 3, 2, 17, 18, and 8 for RGB, NIR, Event, CP, and Thermal, respectively.
Phase~II restores Rank-1 for all five queries and all top-5 matches for Event, CP, and Thermal.

\setlength{\dbltextfloatsep}{12pt plus 2pt minus 2pt}
\section{MI-Bench Construction and Details}
\label{sec:supp_benchmark_details}

\begin{table*}[t]
    \centering
    \caption{Statistics of MI-Bench. $Q$ and $G$ denote query and gallery images.
    $X$ denotes the non-RGB modality (CP: Color-Pencil).
    Test counts refer to curated query and gallery pools before protocol-specific
    sampling and filtering (\cref{sec:supp_eval_rules}).}
    \label{tab:mi_reid_benchmark}
    \scriptsize
    \setlength{\tabcolsep}{3pt}
    \renewcommand{\arraystretch}{1.0}
    \begin{tabular*}{\textwidth}{@{\extracolsep{\fill}}cllrrrr@{}}
        \toprule
        \multirow{2}{*}{Stage} & \multirow{2}{*}{Task ($Q \to G$)} & \multirow{2}{*}{Source dataset(s)}
        & \multicolumn{2}{c}{Training split} & \multicolumn{2}{c}{Test split} \\
        \cmidrule(lr){4-5}\cmidrule(lr){6-7}
        & & & IDs & Images (RGB / $X$) & IDs & Images ($Q$ / RGB $G$) \\
        \midrule
        1 & RGB $\to$ RGB     & MSMT17              & 500 & 14,212 / --      & 3,060 & 11,659 / 82,161 \\
        2 & NIR $\to$ RGB     & SYSU-MM01           & 395 & 22,258 / 11,909  & 96    & 3,803 / 6,775 \\
        3 & Event $\to$ RGB   & EvReID              & 333 & 9,485 / 9,482    & 160   & 2,293 / 2,293 \\
        4 & CP $\to$ RGB      & ORBench (LLCM)      & 301 & 9,650 / 5,418    & 208   & 3,744 / 6,430 \\
        5 & Thermal $\to$ RGB & RegDB + RGBNT201-C  & 377 & 6,011 / 6,011    & 236   & 2,531 / 2,425 \\
        6 & Sketch $\to$ RGB  & MaSk1K              & 498 & 1,000 / 2,331    & 498   & 2,370 / 1,000 \\
        \addlinespace[2pt]
        \textbf{Total} & \textbf{6 modalities} & --
        & \textbf{2,404} & \textbf{62,616 / 35,151}
        & \textbf{4,258} & \textbf{26,400 / 101,084} \\
        \bottomrule
    \end{tabular*}
\end{table*}

\begin{figure*}[t]
    \centering
    \includegraphics[width=0.7\textwidth]{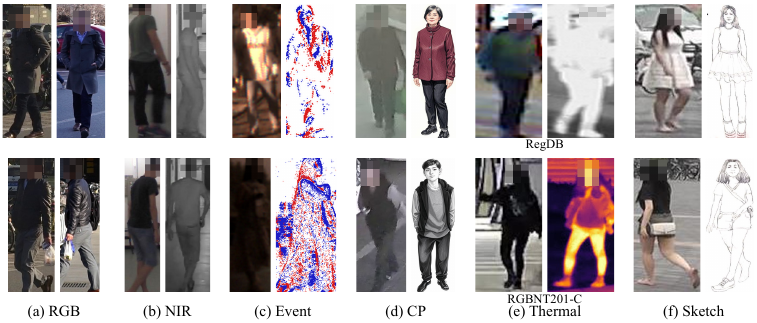}
    \caption{Examples from the six MI-Bench stages. Each pair shows an RGB
    gallery image (left) and a same-identity query image (right).
    The two Thermal examples come from RegDB and RGBNT201-C, respectively.}
    \label{sup:fig:samples}
\end{figure*}

\subsection{Split Overview and Identity Isolation}
\label{sec:supp_isolation}

\cref{tab:mi_reid_benchmark} summarizes the source datasets and split statistics of MI-Bench, and \cref{sup:fig:samples} shows same-identity RGB gallery and cross-modal query pairs across the six stages. 
Each stage preserves its source train/test identity boundary and caps training identities at $500$, using all available training identities when fewer than $500$ exist.
For MSMT17, the $500$ identities are sampled from its official training partition.
To keep identities disjoint across stages, Stage~1 (RGB) uses MSMT17~\cite{wei2018person}, and Stage~6 (Sketch) uses the Market-1501-derived MaSk1K~\cite{zheng2015scalable,lin2023beyond}.
ORBench~\cite{zuo2026reid5o} contains subsets derived from both SYSU-MM01~\cite{wu2017rgb} and LLCM~\cite{zhang2023diverse}.
Stage~4 (CP) retains its LLCM-derived Color-Pencil subset to keep its identities separate from Stage~2 (SYSU-MM01).

Stage~5 (Thermal) combines RegDB~\cite{nguyen2017person} (trial~1, 206 train / 206 test identities) with the RGB--Thermal split of RGBNT201~\cite{zheng2021robust}, provided in its RGBNT201-C cross-modal reorganization (171 train / 30 test identities).
Identities from the two sources are assigned disjoint label ranges to prevent numeric ID collisions.

\subsection{Image-Level Curation of EvReID}
\label{sec:supp_evreid_curation}

We construct image-level RGB--Event retrieval samples from EvReID~\cite{wang2026person}, preserving its original train/test identity split and tracklet, view, and frame-index metadata.

\begin{table*}[t]
\centering
\caption{MI-Bench Standard Rank-1 (\%).}
\label{sup:tab:mi_standard}
\begingroup
\scriptsize
\definecolor{suppBest}{RGB}{190,28,36}
\definecolor{suppSecond}{RGB}{31,77,166}
\setlength{\tabcolsep}{2.3pt}
\renewcommand{\arraystretch}{1.0}
\begin{tabular*}{\textwidth}{@{\extracolsep{\fill}}llrrrrrrrrr@{}}
\toprule
Method & Backbone & \multicolumn{6}{c}{Per-modality $\mathrm{R}@1{\uparrow}$} & Init.$\!\uparrow$ & Mean$\!\uparrow$ & AF$\!\downarrow$ \\
\cmidrule(lr){3-8}
 & & RGB & NIR & Event & CP & Thermal & Sketch & & & \\
\midrule
Joint-Train & ViT/CLIP & 82.15 & 57.61 & 61.24 & 76.71 & 71.20 & 35.06 & -- & 63.99 & -- \\
Plain SFT & ViT/CLIP & 54.17 & 36.70 & 15.53 & 58.12 & 45.20 & 38.65 & 63.27 & 41.39 & 26.25 \\
Frozen + LoRA & ViT/CLIP & 81.89 & 49.50 & 1.69 & 73.26 & 47.33 & 26.88 & 46.76 & 46.76 & 0.00 \\
\midrule
LwF~\cite{li2017learning} & ViT/IN & 59.88 & 17.52 & 11.32 & 59.35 & 19.91 & 19.41 & 41.79 & 31.23 & 12.67 \\
iCaRL~\cite{rebuffi2017icarl}$^{\mathrm{R}}$ & ViT/IN & 61.41 & 33.50 & 34.01 & 66.05 & 43.38 & 21.48 & 42.92 & 43.31 & -0.46 \\
BiC~\cite{wu2019large}$^{\mathrm{R}}$ & ViT/IN & 66.95 & 33.29 & 28.49 & 67.39 & 30.70 & 18.19 & 40.04 & 40.83 & -0.95 \\
WA~\cite{zhao2020maintaining}$^{\mathrm{R}}$ & ViT/IN & 68.14 & 32.59 & 32.75 & 67.95 & 31.17 & 17.89 & 40.52 & 41.75 & \textcolor{suppBest}{\underline{\textbf{-1.47}}} \\
\midrule
TTQK~\cite{xing2024lifelong}$^{\mathrm{R}}$ & ViT/IN & 62.97 & 30.03 & 29.58 & 62.63 & 28.92 & 19.75 & 43.30 & 38.98 & 5.18 \\
DASK~\cite{xu2025dask} & R50/IN & 35.14 & 22.29 & 9.40 & 41.64 & 24.50 & 15.49 & 36.46 & 24.74 & 14.06 \\
LSTKC++~\cite{xu2025long} & R50/IN & 58.80 & 26.69 & 2.95 & 54.19 & 17.58 & 8.52 & 27.10 & 28.13 & \textcolor{suppSecond}{\textbf{-1.23}} \\
DKP++~\cite{zhou2025distribution} & R50/IN & 42.10 & 25.95 & 12.74 & 49.71 & 46.66 & 17.30 & 43.57 & 32.41 & 13.40 \\
CKDA~\cite{cui2026ckda} & ViT/IN & 68.44 & 33.03 & 21.65 & 65.84 & 40.70 & 14.68 & 42.01 & 40.72 & 1.55 \\
PAD~\cite{wen2026prompt} & ViT/CLIP & 63.54 & 25.77 & 11.70 & 59.91 & 38.21 & \textcolor{suppSecond}{\textbf{29.66}} & \textcolor{suppSecond}{\textbf{54.92}} & 38.13 & 20.15 \\
VLADR~\cite{xu2026vision} & ViT/CLIP & 66.94 & 38.58 & 26.03 & 64.93 & 40.97 & 28.90 & 51.65 & 44.39 & 8.71 \\
DAFC~\cite{liu2026distribution} & ViT/CLIP & 58.54 & 23.44 & 2.95 & 51.71 & 6.44 & 22.74 & 38.41 & 27.64 & 12.92 \\
\midrule
\textbf{BAAR ($K=512$)} & ViT/CLIP & \textcolor{suppSecond}{\textbf{78.77}} & \textcolor{suppSecond}{\textbf{55.67}} & \textcolor{suppSecond}{\textbf{52.05}} & \textcolor{suppBest}{\underline{\textbf{74.97}}} & \textcolor{suppSecond}{\textbf{69.58}} & \textcolor{suppBest}{\underline{\textbf{38.65}}} & \textcolor{suppBest}{\underline{\textbf{63.27}}} & \textcolor{suppSecond}{\textbf{61.61}} & 1.99 \\
\textbf{BAAR ($K=2048$)} & ViT/CLIP & \textcolor{suppBest}{\underline{\textbf{80.66}}} & \textcolor{suppBest}{\underline{\textbf{56.12}}} & \textcolor{suppBest}{\underline{\textbf{56.10}}} & \textcolor{suppSecond}{\textbf{74.44}} & \textcolor{suppBest}{\underline{\textbf{69.77}}} & \textcolor{suppBest}{\underline{\textbf{38.65}}} & \textcolor{suppBest}{\underline{\textbf{63.27}}} & \textcolor{suppBest}{\underline{\textbf{62.62}}} & 0.78 \\
\bottomrule
\end{tabular*}
\endgroup
\end{table*}

\noindent\textbf{Tracklet selection and RGB sampling.}
RGB candidates come from dimension-matched RGB--Event pairs with resolution at least $80 \times 32$ ($H \times W$).
Within each tracklet, we uniformly sample up to $4$ training RGB frames or $2$ test RGB frames in temporal order (including endpoints for multiple frames, or the midpoint for one).
We retain training identities with at least $2$ tracklets and $8$ sampled RGB images, and test identities with at least $2$ tracklets.
This gives $9{,}485$ training and $2{,}293$ gallery images, whose per-tracklet counts set the Event quotas.

\noindent\textbf{Event frame content selection.} 
Near-empty or spatially degenerate Event frames provide little evidence for single-frame retrieval.
We therefore retain frames with resolution at least $64 \times 24$ and at least $1\%$ non-white pixels, and remove those with all rows identical or all columns identical in the red/blue/white polarity map.

Among the remaining candidates, we prioritize frames with richer two-dimensional spatial structure.
To measure this structure, we divide each frame into a $4 \times 4$ grid and compute the red, blue, and white pixel proportions $p_{u,v,c}$ ($u,v \in \{1,\ldots,4\}, c \in \{1,2,3\}$).
These proportions define a spatial-content score $s = \frac{1}{48}\sum_{u,v,c}(p_{u,v,c} - \bar{p}_{u,\cdot,c} - \bar{p}_{\cdot,v,c} + \bar{p}_{\cdot,\cdot,c})^2$, where the barred terms are the grid-row, grid-column, and global means for each color.
The score measures the residual variation after removing row and column effects.
Purely horizontal or vertical stripes therefore receive a zero score, while variation across both directions contributes to frame selection.
Within each retained tracklet, we select the highest-scoring frames up to its Event sampling quota, preferring earlier frames in a tie and keeping all valid candidates when fewer than the quota are available.

The resulting image-level dataset contains $333$ training identities ($9{,}485$ RGB / $9{,}482$ Event images) and $160$ test identities ($2{,}293$ Event queries / $2{,}293$ RGB gallery images), aligned by identity and tracklet.

\subsection{Stage-Specific Evaluation Protocols}
\label{sec:supp_eval_rules}

Both evaluation protocols share identical query sets, gallery candidates, and the following stage-specific ranking rules:
\begin{itemize}
    \item \textbf{MSMT17 (Stage~1):} Gallery images sharing both the query's identity and camera are excluded.
    \item \textbf{SYSU-MM01 (Stage~2):} Under the official NIR$\to$RGB all-search single-shot protocol~\cite{wu2017rgb}, $10$ fixed trials sample one image per identity per RGB camera ($301$ gallery images per trial) from the $6{,}775$-image candidate pool and average the scores. Camera-2 gallery images are excluded for Camera-3 queries, reporting identity-deduplicated CMC and instance-level mAP.
    \item \textbf{EvReID (Stage~3):} For cross-view retrieval, we rank the $2{,}293$ Event queries against all $2{,}293$ RGB gallery images, excluding same-identity items from the query's tracklet or camera view. Removing queries without a valid cross-view positive leaves $1{,}829$ queries ($89$ identities) for metric averaging.
    \item \textbf{ORBench-LLCM (Stage~4):} Each curated CP query is ranked against the complete curated RGB gallery.
    \item \textbf{Thermal (Stage~5):} We merge RegDB trial~1 and RGBNT201-C, evaluating all $2{,}531$ queries ($236$ identities) against the combined $2{,}425$-image RGB gallery.
    \item \textbf{Sketch (Stage~6):} All MaSk1K styles (A--F) query the full RGB gallery.
\end{itemize}
    
\Needspace{12\baselineskip}
\section{Detailed Per-Task and Per-Domain Results}
\label{sec:supp_detailed_results}

Complete per-task and per-domain results are reported for
MI-Bench (\cref{sup:tab:mi_standard,sup:tab:mi_compatible,sup:tab:mi_compatible_r1}),
VI-LReID (\cref{sup:tab:vi}),
visible-light AKA (\cref{sup:tab:aka_seen,sup:tab:aka_seen_compatible,sup:tab:aka_unseen,sup:tab:aka_unseen_comparison}),
and CH-LReID (\cref{sup:tab:ch,sup:tab:ch_compatible}).
All retrieval scores and AF are reported in \%.
For MI-Bench, Mean and Init.\ average final and initial performance over six tasks, respectively.
AF averages the initial-to-final decrease over the five historical tasks, using the metric reported in each table.
ViT, R50, and IN denote ViT-B/16, ResNet-50, and ImageNet pretraining.
Superscript $^{\mathrm{R}}$ denotes replay.
Red/blue mark the best/second-best results, excluding reference
strategies (Joint-Train, Plain SFT, and \mbox{Frozen + LoRA}).

\begin{table*}[t]
\centering
\caption{MI-Bench Re-indexing-Free mAP (\%).}
\label{sup:tab:mi_compatible}
\begingroup
\scriptsize
\definecolor{suppBest}{RGB}{190,28,36}
\definecolor{suppSecond}{RGB}{31,77,166}
\setlength{\tabcolsep}{2.3pt}
\renewcommand{\arraystretch}{1.0}
\begin{tabular*}{\textwidth}{@{\extracolsep{\fill}}llrrrrrrrrr@{}}
\toprule
Method & Backbone & \multicolumn{6}{c}{Per-modality mAP$\!\uparrow$} & Init.$\!\uparrow$ & Mean$\!\uparrow$ & AF$\!\downarrow$ \\
\cmidrule(lr){3-8}
 & & RGB & NIR & Event & CP & Thermal & Sketch & & & \\
\midrule
Plain SFT & ViT/CLIP & 15.36 & 33.03 & 14.25 & 43.35 & 41.61 & 40.53 & 57.01 & 31.36 & 30.78 \\
Frozen + LoRA & ViT/CLIP & 61.26 & 48.94 & 3.13 & 62.37 & 46.10 & 29.88 & 41.95 & 41.95 & 0.00 \\
\midrule
LwF~\cite{li2017learning} & ViT/IN & 25.52 & 14.70 & 8.22 & 34.83 & 12.04 & 23.09 & 36.47 & 19.73 & 20.08 \\
iCaRL~\cite{rebuffi2017icarl}$^{\mathrm{R}}$ & ViT/IN & 21.65 & 25.84 & 13.95 & 29.83 & 14.15 & 25.81 & 37.67 & 21.87 & 18.95 \\
BiC~\cite{wu2019large}$^{\mathrm{R}}$ & ViT/IN & 31.31 & 31.57 & 26.31 & 51.43 & 27.93 & 22.74 & 35.24 & 31.88 & 4.02 \\
WA~\cite{zhao2020maintaining}$^{\mathrm{R}}$ & ViT/IN & 33.68 & 32.93 & 28.28 & 52.36 & 28.06 & 22.69 & 35.67 & 33.00 & 3.20 \\
\midrule
TTQK~\cite{xing2024lifelong}$^{\mathrm{R}}$ & ViT/IN & 30.79 & 33.35 & 26.72 & 43.22 & 29.65 & 24.38 & 38.65 & 31.35 & 8.75 \\
DASK~\cite{xu2025dask} & R50/IN & 0.36 & 15.44 & 5.18 & 28.26 & 22.98 & 19.27 & 29.39 & 15.25 & 16.97 \\
LSTKC++~\cite{xu2025long} & R50/IN & 13.06 & 17.43 & 3.39 & 38.89 & 19.51 & 11.59 & 21.64 & 17.31 & 5.20 \\
DKP++~\cite{zhou2025distribution} & R50/IN & 0.69 & 11.91 & 5.55 & 25.44 & 37.82 & 18.77 & 34.74 & 16.70 & 21.65 \\
CKDA~\cite{cui2026ckda} & ViT/IN & 40.66 & 30.51 & 18.16 & 52.60 & 38.91 & 18.40 & 35.79 & 33.21 & 3.10 \\
PAD~\cite{wen2026prompt} & ViT/CLIP & 7.04 & 21.14 & 11.67 & 41.01 & 36.48 & 31.16 & \textcolor{suppSecond}{\textbf{47.63}} & 24.75 & 27.46 \\
VLADR~\cite{xu2026vision} & ViT/CLIP & 29.92 & 35.79 & 18.25 & 52.95 & 39.60 & \textcolor{suppSecond}{\textbf{32.37}} & 45.68 & 34.81 & 13.04 \\
DAFC~\cite{liu2026distribution} & ViT/CLIP & 8.28 & 18.11 & 7.38 & 38.44 & 9.39 & 27.92 & 35.29 & 18.25 & 20.45 \\
\midrule
\textbf{BAAR ($K=512$)} & ViT/CLIP & \textcolor{suppSecond}{\textbf{56.94}} & \textcolor{suppSecond}{\textbf{55.95}} & \textcolor{suppSecond}{\textbf{42.66}} & \textcolor{suppSecond}{\textbf{63.49}} & \textcolor{suppBest}{\underline{\textbf{69.58}}} & \textcolor{suppBest}{\underline{\textbf{40.53}}} & \textcolor{suppBest}{\underline{\textbf{57.01}}} & \textcolor{suppSecond}{\textbf{54.86}} & \textcolor{suppSecond}{\textbf{2.58}} \\
\textbf{BAAR ($K=2048$)} & ViT/CLIP & \textcolor{suppBest}{\underline{\textbf{59.75}}} & \textcolor{suppBest}{\underline{\textbf{57.56}}} & \textcolor{suppBest}{\underline{\textbf{46.15}}} & \textcolor{suppBest}{\underline{\textbf{63.73}}} & \textcolor{suppSecond}{\textbf{69.56}} & \textcolor{suppBest}{\underline{\textbf{40.53}}} & \textcolor{suppBest}{\underline{\textbf{57.01}}} & \textcolor{suppBest}{\underline{\textbf{56.21}}} & \textcolor{suppBest}{\underline{\textbf{0.95}}} \\
\bottomrule
\end{tabular*}
\endgroup
\end{table*}

\begin{table*}[t]
\centering
\caption{MI-Bench Re-indexing-Free Rank-1 (\%).}
\label{sup:tab:mi_compatible_r1}
\begingroup
\scriptsize
\definecolor{suppBest}{RGB}{190,28,36}
\definecolor{suppSecond}{RGB}{31,77,166}
\setlength{\tabcolsep}{2.3pt}
\renewcommand{\arraystretch}{1.0}
\begin{tabular*}{\textwidth}{@{\extracolsep{\fill}}llrrrrrrrrr@{}}
\toprule
Method & Backbone & \multicolumn{6}{c}{Per-modality $\mathrm{R}@1{\uparrow}$} & Init.$\!\uparrow$ & Mean$\!\uparrow$ & AF$\!\downarrow$ \\
\cmidrule(lr){3-8}
 & & RGB & NIR & Event & CP & Thermal & Sketch & & & \\
\midrule
Plain SFT & ViT/CLIP & 26.55 & 30.10 & 14.98 & 55.32 & 40.73 & 38.65 & 63.27 & 34.39 & 34.66 \\
Frozen + LoRA & ViT/CLIP & 81.89 & 49.50 & 1.69 & 73.26 & 47.33 & 26.88 & 46.76 & 46.76 & 0.00 \\
\midrule
LwF~\cite{li2017learning} & ViT/IN & 44.03 & 12.02 & 9.19 & 46.45 & 10.35 & 19.41 & 41.79 & 23.57 & 21.86 \\
iCaRL~\cite{rebuffi2017icarl}$^{\mathrm{R}}$ & ViT/IN & 39.20 & 20.94 & 14.71 & 39.80 & 11.02 & 21.48 & 42.92 & 24.52 & 22.08 \\
BiC~\cite{wu2019large}$^{\mathrm{R}}$ & ViT/IN & 53.44 & 27.59 & 27.12 & 62.87 & 24.50 & 18.19 & 40.04 & 35.62 & 5.31 \\
WA~\cite{zhao2020maintaining}$^{\mathrm{R}}$ & ViT/IN & 56.61 & 28.23 & 29.41 & 64.66 & 25.29 & 17.89 & 40.52 & 37.02 & 4.21 \\
\midrule
TTQK~\cite{xing2024lifelong}$^{\mathrm{R}}$ & ViT/IN & 51.72 & 28.03 & 26.46 & 49.95 & 26.20 & 19.75 & 43.30 & 33.68 & 11.54 \\
DASK~\cite{xu2025dask} & R50/IN & 0.73 & 12.64 & 5.52 & 39.85 & 21.61 & 15.49 & 36.46 & 15.97 & 24.59 \\
LSTKC++~\cite{xu2025long} & R50/IN & 30.65 & 15.23 & 2.73 & 54.03 & 17.74 & 8.52 & 27.10 & 21.48 & 6.74 \\
DKP++~\cite{zhou2025distribution} & R50/IN & 0.62 & 8.56 & 7.33 & 40.38 & 39.00 & 17.30 & 43.57 & 18.86 & 29.65 \\
CKDA~\cite{cui2026ckda} & ViT/IN & 66.09 & 29.72 & 21.87 & 67.52 & 39.67 & 14.68 & 42.01 & 39.93 & \textcolor{suppSecond}{\textbf{2.50}} \\
PAD~\cite{wen2026prompt} & ViT/CLIP & 17.95 & 17.91 & 12.58 & 55.34 & 36.98 & \textcolor{suppSecond}{\textbf{29.66}} & \textcolor{suppSecond}{\textbf{54.92}} & 28.40 & 31.82 \\
VLADR~\cite{xu2026vision} & ViT/CLIP & 48.86 & 32.91 & 19.85 & 67.20 & 39.98 & 28.90 & 51.65 & 39.62 & 14.44 \\
DAFC~\cite{liu2026distribution} & ViT/CLIP & 11.96 & 14.39 & 7.44 & 47.97 & 6.84 & 22.74 & 38.41 & 18.55 & 23.82 \\
\midrule
\textbf{BAAR ($K=512$)} & ViT/CLIP & \textcolor{suppSecond}{\textbf{77.90}} & \textcolor{suppSecond}{\textbf{54.32}} & \textcolor{suppSecond}{\textbf{50.41}} & \textcolor{suppSecond}{\textbf{73.85}} & \textcolor{suppBest}{\underline{\textbf{70.25}}} & \textcolor{suppBest}{\underline{\textbf{38.65}}} & \textcolor{suppBest}{\underline{\textbf{63.27}}} & \textcolor{suppSecond}{\textbf{60.90}} & 2.85 \\
\textbf{BAAR ($K=2048$)} & ViT/CLIP & \textcolor{suppBest}{\underline{\textbf{80.38}}} & \textcolor{suppBest}{\underline{\textbf{56.39}}} & \textcolor{suppBest}{\underline{\textbf{54.51}}} & \textcolor{suppBest}{\underline{\textbf{74.09}}} & \textcolor{suppSecond}{\textbf{70.13}} & \textcolor{suppBest}{\underline{\textbf{38.65}}} & \textcolor{suppBest}{\underline{\textbf{63.27}}} & \textcolor{suppBest}{\underline{\textbf{62.36}}} & \textcolor{suppBest}{\underline{\textbf{1.09}}} \\
\bottomrule
\end{tabular*}
\endgroup
\end{table*}

\begin{table*}[t]
\centering
\caption{VI-LReID results under standard retrieval (\%).}
\label{sup:tab:vi}
\begingroup
\scriptsize
\definecolor{suppBest}{RGB}{190,28,36}
\definecolor{suppSecond}{RGB}{31,77,166}
\setlength{\tabcolsep}{2.3pt}
\renewcommand{\arraystretch}{1.0}
\begin{tabular*}{\textwidth}{@{\extracolsep{\fill}}llrrrrrrrrrr@{}}
\toprule
Method & Backbone & \multicolumn{2}{c}{RegDB} & \multicolumn{2}{c}{SYSU-MM01} & \multicolumn{2}{c}{LLCM} & \multicolumn{2}{c}{VCM} & \multicolumn{2}{c}{Mean} \\
\cmidrule(lr){3-4}\cmidrule(lr){5-6}\cmidrule(lr){7-8}\cmidrule(lr){9-10}\cmidrule(lr){11-12}
 & & $\mathrm{mAP}{\uparrow}$ & $\mathrm{R}@1{\uparrow}$ & $\mathrm{mAP}{\uparrow}$ & $\mathrm{R}@1{\uparrow}$ & $\mathrm{mAP}{\uparrow}$ & $\mathrm{R}@1{\uparrow}$ & $\mathrm{mAP}{\uparrow}$ & $\mathrm{R}@1{\uparrow}$ & $\mathrm{mAP}{\uparrow}$ & $\mathrm{R}@1{\uparrow}$ \\
\midrule
\multicolumn{12}{l}{\textit{Reference strategies}} \\
Joint-Train & ViT/CLIP & 75.86 & 78.01 & 55.46 & 53.28 & 59.89 & 51.91 & 31.61 & 41.34 & 55.71 & 56.13 \\
Plain SFT & ViT/CLIP & 13.14 & 12.62 & 33.85 & 34.25 & 27.71 & 22.01 & 31.15 & 43.02 & 26.46 & 27.97 \\
\midrule
LwF~\cite{li2017learning}$^{\mathrm{R}}$ & ViT/IN & 26.90 & 26.10 & 30.90 & 30.30 & 39.10 & 34.50 & 18.20 & 30.00 & 28.80 & 30.20 \\
LSTKC~\cite{xu2024lstkc} & ViT/IN & 35.00 & 35.40 & 32.70 & 34.30 & 39.60 & 35.10 & 15.10 & 25.30 & 30.60 & 32.50 \\
DKP~\cite{xu2024distribution} & ViT/IN & 30.30 & 32.70 & 30.90 & 32.80 & 37.30 & 32.20 & 15.20 & 26.30 & 28.40 & 31.00 \\
DASK~\cite{xu2025dask} & ViT/IN & 21.60 & 25.60 & 28.10 & 32.30 & 39.60 & 36.20 & 14.10 & 27.40 & 25.90 & 30.40 \\
CKDA~\cite{cui2026ckda} & ViT/IN & 57.00 & 60.40 & 34.70 & 37.30 & 37.80 & 31.50 & 15.60 & 28.20 & 36.30 & 39.40 \\
PP-IPG~\cite{luo2025lifelong}$^{\mathrm{R}}$ & ViT/IN & 59.00 & 58.80 & 32.70 & 35.20 & 44.40 & \textcolor{suppBest}{\underline{\textbf{50.80}}} & \textcolor{suppBest}{\underline{\textbf{35.30}}} & 23.30 & 42.80 & 42.00 \\
\textbf{BAAR ($K=512$)} & ViT/CLIP & \textcolor{suppSecond}{\textbf{73.66}} & \textcolor{suppSecond}{\textbf{77.43}} & \textcolor{suppSecond}{\textbf{54.58}} & \textcolor{suppSecond}{\textbf{54.35}} & \textcolor{suppSecond}{\textbf{53.39}} & 44.36 & 34.29 & \textcolor{suppBest}{\underline{\textbf{46.40}}} & \textcolor{suppSecond}{\textbf{53.98}} & \textcolor{suppSecond}{\textbf{55.64}} \\
\textbf{BAAR ($K=2048$)} & ViT/CLIP & \textcolor{suppBest}{\underline{\textbf{75.59}}} & \textcolor{suppBest}{\underline{\textbf{79.66}}} & \textcolor{suppBest}{\underline{\textbf{55.41}}} & \textcolor{suppBest}{\underline{\textbf{54.91}}} & \textcolor{suppBest}{\underline{\textbf{53.81}}} & \textcolor{suppSecond}{\textbf{45.03}} & \textcolor{suppSecond}{\textbf{34.32}} & \textcolor{suppSecond}{\textbf{45.94}} & \textcolor{suppBest}{\underline{\textbf{54.78}}} & \textcolor{suppBest}{\underline{\textbf{56.39}}} \\
\bottomrule
\end{tabular*}
\endgroup
\end{table*}

\begin{table*}[t]
\centering
\caption{AKA seen-domain results under standard retrieval (\%).
AdalReID uses CUHK03-NP detected images.}
\label{sup:tab:aka_seen}
\begingroup
\scriptsize
\definecolor{suppBest}{RGB}{190,28,36}
\definecolor{suppSecond}{RGB}{31,77,166}
\setlength{\tabcolsep}{2.3pt}
\renewcommand{\arraystretch}{1.0}
\begin{tabular*}{\textwidth}{@{\extracolsep{\fill}}llrrrrrrrrrrrr@{}}
\toprule
Method & Backbone & \multicolumn{2}{c}{Market-1501} & \multicolumn{2}{c}{CUHK-SYSU} & \multicolumn{2}{c}{DukeMTMC} & \multicolumn{2}{c}{MSMT17} & \multicolumn{2}{c}{CUHK03} & \multicolumn{2}{c}{Mean} \\
\cmidrule(lr){3-4}\cmidrule(lr){5-6}\cmidrule(lr){7-8}\cmidrule(lr){9-10}\cmidrule(lr){11-12}\cmidrule(lr){13-14}
 & & $\mathrm{mAP}{\uparrow}$ & $\mathrm{R}@1{\uparrow}$ & $\mathrm{mAP}{\uparrow}$ & $\mathrm{R}@1{\uparrow}$ & $\mathrm{mAP}{\uparrow}$ & $\mathrm{R}@1{\uparrow}$ & $\mathrm{mAP}{\uparrow}$ & $\mathrm{R}@1{\uparrow}$ & $\mathrm{mAP}{\uparrow}$ & $\mathrm{R}@1{\uparrow}$ & $\mathrm{mAP}{\uparrow}$ & $\mathrm{R}@1{\uparrow}$ \\
\midrule
\multicolumn{14}{l}{\textit{Offline reference}} \\
Joint-Train & ViT/CLIP & 87.83 & 94.57 & 93.59 & 94.21 & 81.96 & 89.63 & 60.46 & 80.95 & 76.77 & 78.71 & 80.12 & 87.61 \\
\midrule
\multicolumn{14}{l}{\textit{Order 1}} \\
Plain SFT & ViT/CLIP & 67.61 & 84.14 & 88.44 & 89.55 & 56.35 & 72.76 & 35.91 & 63.11 & 78.34 & 80.64 & 65.33 & 78.04 \\
\midrule
LwF~\cite{li2017learning} & R50/IN & 56.30 & 77.10 & 72.90 & 75.10 & 29.60 & 46.50 & 6.00 & 16.60 & 36.10 & 37.50 & 40.20 & 50.60 \\
LSTKC~\cite{xu2024lstkc} & R50/IN & 54.70 & 76.00 & 81.10 & 83.40 & 49.40 & 66.20 & 20.00 & 43.20 & 44.70 & 46.50 & 50.00 & 63.10 \\
DKP~\cite{xu2024distribution} & R50/IN & 60.30 & 80.60 & 83.60 & 85.40 & 51.60 & 68.40 & 19.70 & 41.80 & 43.60 & 44.20 & 51.80 & 64.10 \\
DASK~\cite{xu2025dask} & R50/IN & 61.20 & 82.30 & 81.90 & 83.70 & 58.50 & 74.60 & 29.10 & 57.60 & 46.20 & 48.10 & 55.40 & 69.30 \\
PAD~\cite{wen2026prompt} & ViT/CLIP & 81.20 & 92.00 & 92.60 & 93.50 & 64.90 & 77.80 & 46.90 & 72.00 & 68.10 & 69.50 & 70.70 & 81.00 \\
VIA~\cite{peng2026dynamic} & ViT/CLIP & 84.20 & 93.20 & \textcolor{suppBest}{\underline{\textbf{93.90}}} & \textcolor{suppBest}{\underline{\textbf{95.00}}} & \textcolor{suppBest}{\underline{\textbf{79.90}}} & \textcolor{suppBest}{\underline{\textbf{89.30}}} & \textcolor{suppBest}{\underline{\textbf{57.50}}} & \textcolor{suppBest}{\underline{\textbf{79.70}}} & 72.70 & 75.60 & \textcolor{suppSecond}{\textbf{77.70}} & \textcolor{suppBest}{\underline{\textbf{86.60}}} \\
VLADR~\cite{xu2026vision} & ViT/CLIP & 79.70 & 90.90 & 91.90 & 92.60 & 78.20 & 85.10 & 46.00 & 71.60 & 67.60 & 69.90 & 72.70 & 83.20 \\
AdalReID~\cite{qian2026adalreid} & ViT/CLIP & \textcolor{suppBest}{\underline{\textbf{86.30}}} & \textcolor{suppBest}{\underline{\textbf{93.70}}} & \textcolor{suppSecond}{\textbf{93.70}} & \textcolor{suppSecond}{\textbf{94.60}} & 76.00 & 86.10 & \textcolor{suppSecond}{\textbf{56.20}} & \textcolor{suppSecond}{\textbf{79.20}} & 70.30 & 74.20 & 76.50 & 85.60 \\
\textbf{BAAR ($K=512$)} & ViT/CLIP & 85.46 & 93.35 & 93.32 & 93.97 & \textcolor{suppSecond}{\textbf{79.28}} & 87.57 & 54.34 & 75.63 & \textcolor{suppBest}{\underline{\textbf{75.68}}} & \textcolor{suppBest}{\underline{\textbf{77.43}}} & 77.61 & 85.59 \\
\textbf{BAAR ($K=2048$)} & ViT/CLIP & \textcolor{suppSecond}{\textbf{85.97}} & \textcolor{suppSecond}{\textbf{93.53}} & 93.40 & 94.07 & \textcolor{suppSecond}{\textbf{79.28}} & \textcolor{suppSecond}{\textbf{87.61}} & 54.74 & 75.88 & \textcolor{suppSecond}{\textbf{75.44}} & \textcolor{suppSecond}{\textbf{77.07}} & \textcolor{suppBest}{\underline{\textbf{77.77}}} & \textcolor{suppSecond}{\textbf{85.63}} \\
\midrule
\multicolumn{14}{l}{\textit{Order 2}} \\
Plain SFT & ViT/CLIP & 75.23 & 88.60 & 89.78 & 90.52 & 57.13 & 73.61 & 29.26 & 56.15 & 78.25 & 79.86 & 65.93 & 77.75 \\
\midrule
LwF~\cite{li2017learning} & R50/IN & 34.40 & 58.60 & 70.00 & 73.00 & 42.70 & 61.70 & 5.10 & 14.30 & 34.10 & 34.10 & 37.20 & 48.40 \\
LSTKC~\cite{xu2024lstkc} & R50/IN & 55.10 & 76.70 & 82.30 & 83.80 & 49.90 & 67.60 & 14.60 & 34.00 & 46.30 & 48.10 & 49.60 & 62.10 \\
DKP~\cite{xu2024distribution} & R50/IN & 60.60 & 81.00 & 83.00 & 84.90 & 53.40 & 70.50 & 14.50 & 33.30 & 45.00 & 46.10 & 51.30 & 63.20 \\
DASK~\cite{xu2025dask} & R50/IN & 71.60 & 87.70 & 84.80 & 86.20 & 55.70 & 74.40 & 25.20 & 51.90 & 48.40 & 49.80 & 57.10 & 70.00 \\
PAD~\cite{wen2026prompt} & ViT/CLIP & 77.50 & 89.80 & 93.90 & \textcolor{suppSecond}{\textbf{94.90}} & 71.10 & 82.60 & 37.70 & 64.00 & 66.40 & 68.50 & 69.30 & 80.00 \\
VIA~\cite{peng2026dynamic} & ViT/CLIP & \textcolor{suppBest}{\underline{\textbf{88.20}}} & \textcolor{suppBest}{\underline{\textbf{95.10}}} & \textcolor{suppBest}{\underline{\textbf{94.10}}} & \textcolor{suppBest}{\underline{\textbf{95.00}}} & 76.80 & 87.20 & \textcolor{suppSecond}{\textbf{54.60}} & \textcolor{suppBest}{\underline{\textbf{78.00}}} & 73.30 & 75.40 & 77.40 & \textcolor{suppBest}{\underline{\textbf{86.20}}} \\
VLADR~\cite{xu2026vision} & ViT/CLIP & 80.40 & 91.20 & 92.80 & 93.30 & 69.70 & 82.60 & 41.60 & 68.00 & 68.80 & 70.40 & 70.70 & 81.10 \\
AdalReID~\cite{qian2026adalreid} & ViT/CLIP & 84.80 & 93.20 & 93.20 & 94.00 & 77.90 & \textcolor{suppBest}{\underline{\textbf{87.90}}} & 51.10 & 75.20 & 69.70 & 71.90 & 75.30 & 84.40 \\
\textbf{BAAR ($K=512$)} & ViT/CLIP & 86.72 & \textcolor{suppSecond}{\textbf{93.53}} & 93.78 & 94.31 & \textcolor{suppSecond}{\textbf{78.55}} & 86.94 & 54.46 & 75.54 & \textcolor{suppBest}{\underline{\textbf{75.29}}} & \textcolor{suppSecond}{\textbf{76.57}} & \textcolor{suppSecond}{\textbf{77.76}} & 85.38 \\
\textbf{BAAR ($K=2048$)} & ViT/CLIP & \textcolor{suppSecond}{\textbf{86.74}} & \textcolor{suppSecond}{\textbf{93.53}} & \textcolor{suppSecond}{\textbf{93.91}} & 94.55 & \textcolor{suppBest}{\underline{\textbf{78.83}}} & \textcolor{suppSecond}{\textbf{87.30}} & \textcolor{suppBest}{\underline{\textbf{55.26}}} & \textcolor{suppSecond}{\textbf{76.18}} & \textcolor{suppSecond}{\textbf{75.20}} & \textcolor{suppBest}{\underline{\textbf{76.86}}} & \textcolor{suppBest}{\underline{\textbf{77.99}}} & \textcolor{suppSecond}{\textbf{85.68}} \\
\bottomrule
\end{tabular*}
\endgroup
\end{table*}

\begin{table*}[t]
\centering
\caption{AKA seen-domain results under re-indexing-free retrieval (\%). Order 1/2 correspond to RFL-ReID Order 1/2.}
\label{sup:tab:aka_seen_compatible}
\begingroup
\scriptsize
\definecolor{suppBest}{RGB}{190,28,36}
\definecolor{suppSecond}{RGB}{31,77,166}
\setlength{\tabcolsep}{2.3pt}
\renewcommand{\arraystretch}{1.0}
\begin{tabular*}{\textwidth}{@{\extracolsep{\fill}}llrrrrrrrrrrrr@{}}
\toprule
Method & Backbone & \multicolumn{2}{c}{Market-1501} & \multicolumn{2}{c}{CUHK-SYSU} & \multicolumn{2}{c}{DukeMTMC} & \multicolumn{2}{c}{MSMT17} & \multicolumn{2}{c}{CUHK03} & \multicolumn{2}{c}{Mean} \\
\cmidrule(lr){3-4}\cmidrule(lr){5-6}\cmidrule(lr){7-8}\cmidrule(lr){9-10}\cmidrule(lr){11-12}\cmidrule(lr){13-14}
 & & $\mathrm{mAP}{\uparrow}$ & $\mathrm{R}@1{\uparrow}$ & $\mathrm{mAP}{\uparrow}$ & $\mathrm{R}@1{\uparrow}$ & $\mathrm{mAP}{\uparrow}$ & $\mathrm{R}@1{\uparrow}$ & $\mathrm{mAP}{\uparrow}$ & $\mathrm{R}@1{\uparrow}$ & $\mathrm{mAP}{\uparrow}$ & $\mathrm{R}@1{\uparrow}$ & $\mathrm{mAP}{\uparrow}$ & $\mathrm{R}@1{\uparrow}$ \\
\midrule
\multicolumn{14}{l}{\textit{Order 1}} \\
Plain SFT & ViT/CLIP & 65.36 & 78.06 & 76.53 & 75.48 & 50.18 & 61.45 & 29.91 & 46.82 & 78.34 & 80.64 & 60.06 & 68.49 \\
\midrule
LwF~\cite{li2017learning} & R50/IN & 39.10 & 58.00 & 40.00 & 40.70 & 7.80 & 15.30 & 2.60 & 7.10 & 23.30 & 23.90 & 22.60 & 29.00 \\
LSTKC~\cite{xu2024lstkc} & R50/IN & 49.80 & 66.00 & 73.40 & 74.90 & 47.20 & 64.00 & 21.20 & 43.50 & 43.90 & 44.80 & 47.10 & 58.60 \\
DKP~\cite{xu2024distribution} & R50/IN & 35.80 & 52.50 & 50.00 & 49.60 & 38.10 & 55.90 & 17.70 & 37.40 & 42.90 & 44.00 & 36.90 & 47.90 \\
DASK~\cite{xu2025dask} & R50/IN & 43.10 & 58.30 & 60.50 & 60.30 & 53.20 & 70.70 & 27.40 & 52.60 & 49.60 & 50.70 & 46.80 & 58.60 \\
C$^2$R~\cite{cui2024learning} & R50/IN & 62.70 & 79.70 & 64.40 & 66.30 & 26.70 & 41.70 & 6.80 & 15.70 & 37.20 & 37.60 & 39.50 & 48.20 \\
Bi-C$^2$R~\cite{cui2025bi} & R50/IN & 57.10 & 71.20 & 75.10 & 76.40 & 51.30 & 67.80 & 23.30 & 47.40 & 43.60 & 44.50 & 50.10 & 61.50 \\
URCPD~\cite{zhao2026unified} & ViT/IN & 70.60 & 84.40 & 87.40 & \textcolor{suppSecond}{\textbf{88.70}} & 69.30 & 81.40 & 38.00 & 60.50 & 59.60 & 60.90 & 65.00 & 75.20 \\
\textbf{BAAR ($K=512$)} & ViT/CLIP & \textcolor{suppSecond}{\textbf{84.66}} & \textcolor{suppSecond}{\textbf{92.46}} & \textcolor{suppSecond}{\textbf{91.27}} & \textcolor{suppBest}{\underline{\textbf{92.00}}} & \textcolor{suppSecond}{\textbf{79.38}} & \textcolor{suppSecond}{\textbf{87.97}} & \textcolor{suppSecond}{\textbf{57.07}} & \textcolor{suppSecond}{\textbf{77.12}} & \textcolor{suppBest}{\underline{\textbf{77.27}}} & \textcolor{suppBest}{\underline{\textbf{79.21}}} & \textcolor{suppSecond}{\textbf{77.93}} & \textcolor{suppSecond}{\textbf{85.75}} \\
\textbf{BAAR ($K=2048$)} & ViT/CLIP & \textcolor{suppBest}{\underline{\textbf{85.02}}} & \textcolor{suppBest}{\underline{\textbf{92.87}}} & \textcolor{suppBest}{\underline{\textbf{91.40}}} & \textcolor{suppBest}{\underline{\textbf{92.00}}} & \textcolor{suppBest}{\underline{\textbf{79.44}}} & \textcolor{suppBest}{\underline{\textbf{88.55}}} & \textcolor{suppBest}{\underline{\textbf{57.40}}} & \textcolor{suppBest}{\underline{\textbf{77.39}}} & \textcolor{suppSecond}{\textbf{77.25}} & \textcolor{suppSecond}{\textbf{79.14}} & \textcolor{suppBest}{\underline{\textbf{78.10}}} & \textcolor{suppBest}{\underline{\textbf{85.99}}} \\
\midrule
\multicolumn{14}{l}{\textit{Order 2}} \\
Plain SFT & ViT/CLIP & 76.94 & 88.09 & 81.53 & 81.72 & 45.67 & 58.12 & 28.70 & 45.54 & 78.25 & 79.86 & 62.22 & 70.67 \\
\midrule
LwF~\cite{li2017learning} & R50/IN & 9.50 & 19.40 & 38.80 & 37.50 & 15.00 & 22.90 & 1.20 & 3.20 & 20.20 & 19.60 & 16.90 & 20.50 \\
LSTKC~\cite{xu2024lstkc} & R50/IN & 56.00 & 76.40 & 83.30 & 84.70 & 41.00 & 56.10 & 16.30 & 35.40 & 45.80 & 46.80 & 48.50 & 59.90 \\
DKP~\cite{xu2024distribution} & R50/IN & 51.90 & 73.00 & 80.90 & 82.30 & 34.40 & 50.40 & 10.90 & 25.10 & 43.80 & 44.90 & 44.40 & 55.20 \\
DASK~\cite{xu2025dask} & R50/IN & 72.40 & 86.40 & 82.80 & 84.00 & 32.60 & 47.30 & 20.60 & 12.50 & 52.30 & 53.50 & 52.10 & 62.80 \\
C$^2$R~\cite{cui2024learning} & R50/IN & 37.00 & 55.60 & 67.40 & 68.40 & 48.40 & 63.60 & 6.20 & 14.90 & 39.20 & 39.50 & 39.70 & 48.40 \\
Bi-C$^2$R~\cite{cui2025bi} & R50/IN & 56.70 & 77.60 & 83.90 & 85.40 & 51.60 & 66.40 & 18.70 & 38.60 & 45.00 & 47.90 & 51.20 & 63.20 \\
URCPD~\cite{zhao2026unified} & ViT/IN & 42.50 & 67.70 & 83.70 & 85.30 & 62.40 & 77.90 & 25.70 & 48.60 & 58.40 & 59.40 & 54.50 & 67.80 \\
\textbf{BAAR ($K=512$)} & ViT/CLIP & \textcolor{suppSecond}{\textbf{86.67}} & \textcolor{suppSecond}{\textbf{93.82}} & \textcolor{suppSecond}{\textbf{92.14}} & \textcolor{suppSecond}{\textbf{92.97}} & \textcolor{suppSecond}{\textbf{78.14}} & \textcolor{suppSecond}{\textbf{86.71}} & \textcolor{suppSecond}{\textbf{56.10}} & \textcolor{suppSecond}{\textbf{76.55}} & \textcolor{suppSecond}{\textbf{77.06}} & \textcolor{suppSecond}{\textbf{78.79}} & \textcolor{suppSecond}{\textbf{78.02}} & \textcolor{suppSecond}{\textbf{85.77}} \\
\textbf{BAAR ($K=2048$)} & ViT/CLIP & \textcolor{suppBest}{\underline{\textbf{86.80}}} & \textcolor{suppBest}{\underline{\textbf{93.94}}} & \textcolor{suppBest}{\underline{\textbf{92.30}}} & \textcolor{suppBest}{\underline{\textbf{93.21}}} & \textcolor{suppBest}{\underline{\textbf{78.41}}} & \textcolor{suppBest}{\underline{\textbf{87.52}}} & \textcolor{suppBest}{\underline{\textbf{56.69}}} & \textcolor{suppBest}{\underline{\textbf{77.39}}} & \textcolor{suppBest}{\underline{\textbf{77.10}}} & \textcolor{suppBest}{\underline{\textbf{79.00}}} & \textcolor{suppBest}{\underline{\textbf{78.26}}} & \textcolor{suppBest}{\underline{\textbf{86.21}}} \\
\bottomrule
\end{tabular*}
\endgroup
\end{table*}

\begin{table*}[t]
\begin{minipage}[t]{0.48\textwidth}
\vspace{0pt}
\centering
\caption{BAAR ($K = 2048$, ViT/CLIP) on the seven unseen AKA domains, each evaluated with its own gallery (\%).}
\label{sup:tab:aka_unseen}
\begingroup
\scriptsize
\setlength{\tabcolsep}{5pt}
\renewcommand{\arraystretch}{1.0}
\begin{tabular*}{\linewidth}{@{\extracolsep{\fill}}lrrrr@{}}
\toprule
Dataset & \multicolumn{2}{c}{Order 1} & \multicolumn{2}{c}{Order 2} \\
\cmidrule(lr){2-3}\cmidrule(lr){4-5}
 & $\mathrm{mAP}{\uparrow}$ & $\mathrm{R}@1{\uparrow}$ & $\mathrm{mAP}{\uparrow}$ & $\mathrm{R}@1{\uparrow}$ \\
\midrule
CUHK01 & 89.39 & 89.71 & 89.02 & 88.79 \\
CUHK02 & 91.32 & 91.63 & 90.29 & 89.33 \\
VIPeR & 77.38 & 69.94 & 77.05 & 68.99 \\
PRID & 80.69 & 72.00 & 82.27 & 74.00 \\
i-LIDS & 89.07 & 83.33 & 89.93 & 85.00 \\
GRID & 60.36 & 49.60 & 59.80 & 50.40 \\
SenseReID & 64.29 & 55.31 & 64.42 & 55.50 \\
\midrule
Mean & 78.93 & 73.07 & 78.97 & 73.14 \\
\bottomrule
\end{tabular*}
\endgroup

\end{minipage}\hfill
\begin{minipage}[t]{0.48\textwidth}
\vspace{0pt}
\centering
\caption{Average performance on the seven unseen AKA domains under standard retrieval (\%).}
\label{sup:tab:aka_unseen_comparison}
\begingroup
\scriptsize
\definecolor{suppBest}{RGB}{190,28,36}
\definecolor{suppSecond}{RGB}{31,77,166}
\setlength{\tabcolsep}{2.3pt}
\renewcommand{\arraystretch}{1.0}
\begin{tabular*}{\linewidth}{@{\extracolsep{\fill}}llrrrr@{}}
\toprule
Method & Backbone & \multicolumn{2}{c}{Order1} & \multicolumn{2}{c}{Order2} \\
\cmidrule(lr){3-4}\cmidrule(lr){5-6}
 & & $\mathrm{mAP}{\uparrow}$ & $\mathrm{R}@1{\uparrow}$ & $\mathrm{mAP}{\uparrow}$ & $\mathrm{R}@1{\uparrow}$ \\
\midrule
LwF~\cite{li2017learning} & R50/IN & 47.20 & 42.60 & 44.00 & 40.10 \\
LSTKC~\cite{xu2024lstkc} & R50/IN & 57.00 & 49.90 & 57.60 & 49.60 \\
DKP~\cite{xu2024distribution} & R50/IN & 59.20 & 51.60 & 59.00 & 51.60 \\
DASK~\cite{xu2025dask} & R50/IN & 65.30 & 58.40 & 65.50 & 57.90 \\
PAD~\cite{wen2026prompt} & ViT/CLIP & \textcolor{suppSecond}{\textbf{78.60}} & \textcolor{suppSecond}{\textbf{71.40}} & 76.20 & 68.60 \\
VIA~\cite{peng2026dynamic} & ViT/CLIP & 77.10 & 70.80 & 75.80 & 69.00 \\
VLADR~\cite{xu2026vision} & ViT/CLIP & 77.50 & \textcolor{suppSecond}{\textbf{71.40}} & \textcolor{suppSecond}{\textbf{78.20}} & \textcolor{suppSecond}{\textbf{72.10}} \\
AdalReID~\cite{qian2026adalreid} & ViT/CLIP & 76.80 & 70.60 & 76.80 & 70.50 \\
\textbf{BAAR ($K=2048$)} & ViT/CLIP & \textcolor{suppBest}{\underline{\textbf{78.93}}} & \textcolor{suppBest}{\underline{\textbf{73.07}}} & \textcolor{suppBest}{\underline{\textbf{78.97}}} & \textcolor{suppBest}{\underline{\textbf{73.14}}} \\
\bottomrule
\end{tabular*}
\endgroup

\end{minipage}
\end{table*}

\begin{table*}[t]
\centering
\caption{Standard CH-LReID results (\%). SC/CC denote cloth-consistent/cloth-changing retrieval. Mean averages seven settings.}
\label{sup:tab:ch}
\begingroup
\scriptsize
\definecolor{suppBest}{RGB}{190,28,36}
\definecolor{suppSecond}{RGB}{31,77,166}
\setlength{\tabcolsep}{2pt}
\renewcommand{\arraystretch}{1.0}
\begin{tabular*}{\textwidth}{@{\extracolsep{\fill}}llrrrrrrrrrrrrrrrr@{}}
\toprule
Method & Backbone & \multicolumn{2}{c}{Market-1501} & \multicolumn{2}{c}{LTCC-SC} & \multicolumn{2}{c}{LTCC-CC} & \multicolumn{2}{c}{PRCC-SC} & \multicolumn{2}{c}{PRCC-CC} & \multicolumn{2}{c}{MSMT17} & \multicolumn{2}{c}{CUHK03} & \multicolumn{2}{c}{Mean} \\
\cmidrule(lr){3-4}\cmidrule(lr){5-6}\cmidrule(lr){7-8}\cmidrule(lr){9-10}\cmidrule(lr){11-12}\cmidrule(lr){13-14}\cmidrule(lr){15-16}\cmidrule(lr){17-18}
 & & $\mathrm{mAP}{\uparrow}$ & $\mathrm{R}@1{\uparrow}$ & $\mathrm{mAP}{\uparrow}$ & $\mathrm{R}@1{\uparrow}$ & $\mathrm{mAP}{\uparrow}$ & $\mathrm{R}@1{\uparrow}$ & $\mathrm{mAP}{\uparrow}$ & $\mathrm{R}@1{\uparrow}$ & $\mathrm{mAP}{\uparrow}$ & $\mathrm{R}@1{\uparrow}$ & $\mathrm{mAP}{\uparrow}$ & $\mathrm{R}@1{\uparrow}$ & $\mathrm{mAP}{\uparrow}$ & $\mathrm{R}@1{\uparrow}$ & $\mathrm{mAP}{\uparrow}$ & $\mathrm{R}@1{\uparrow}$ \\
\midrule
\multicolumn{18}{l}{\textit{Offline reference}} \\
Joint-Train & ViT/CLIP & 86.33 & 93.62 & 69.46 & 85.85 & 19.52 & 38.27 & 99.56 & 99.95 & 58.01 & 55.60 & 57.57 & 78.77 & 75.77 & 78.00 & 66.60 & 75.72 \\
\midrule
\multicolumn{18}{l}{\textit{Order 1}} \\
Plain SFT & ViT/CLIP & 67.90 & 84.32 & 66.46 & 83.21 & 14.13 & 28.57 & 98.45 & 99.41 & 40.43 & 38.58 & 37.15 & 63.14 & 76.24 & 78.00 & 57.25 & 67.89 \\
\midrule
LwF~\cite{li2017learning} & R50/IN & 44.50 & 65.80 & 21.60 & 40.00 & 5.90 & 12.50 & 87.40 & 91.30 & 25.90 & 26.70 & 4.00 & 11.60 & 25.50 & 25.00 & 30.70 & 39.00 \\
LSTKC~\cite{xu2024lstkc} & R50/IN & 39.90 & 63.40 & 39.60 & 65.40 & 8.30 & 19.40 & 95.90 & 98.90 & 24.00 & 22.90 & 11.50 & 29.20 & 48.10 & \textcolor{suppSecond}{\textbf{50.10}} & 38.20 & 49.90 \\
DKP~\cite{xu2024distribution} & R50/IN & 51.30 & 73.00 & 44.20 & 68.60 & 9.30 & 21.40 & 98.40 & 99.40 & 35.50 & 34.80 & 13.50 & 31.60 & 39.50 & 40.60 & 41.70 & 52.80 \\
DASK~\cite{xu2025dask} & R50/IN & 56.80 & 78.60 & 32.70 & 72.40 & 11.30 & 26.50 & 98.50 & 99.40 & 33.60 & 31.60 & 25.50 & 52.80 & 42.40 & 44.40 & 43.00 & 57.90 \\
DKC~\cite{cui2025dkc} & R50/IN & 57.90 & 78.50 & 49.20 & 72.40 & 10.10 & 25.50 & 98.60 & 99.50 & 36.90 & 35.50 & 16.20 & 36.70 & 40.70 & 42.40 & 44.20 & 55.80 \\
SCORE~\cite{xu2026score} & R50/IN & 63.10 & 82.90 & 58.20 & 78.40 & 11.00 & 25.80 & 98.70 & 99.50 & 36.20 & 36.40 & 23.50 & 50.20 & 44.00 & 45.20 & 47.80 & 59.70 \\
\textbf{BAAR ($K=512$)} & ViT/CLIP & \textcolor{suppSecond}{\textbf{85.31}} & \textcolor{suppBest}{\underline{\textbf{93.26}}} & \textcolor{suppBest}{\underline{\textbf{75.00}}} & \textcolor{suppSecond}{\textbf{88.01}} & \textcolor{suppSecond}{\textbf{18.73}} & \textcolor{suppSecond}{\textbf{35.71}} & \textcolor{suppSecond}{\textbf{99.68}} & \textcolor{suppBest}{\underline{\textbf{100.00}}} & \textcolor{suppSecond}{\textbf{55.26}} & \textcolor{suppSecond}{\textbf{55.29}} & \textcolor{suppSecond}{\textbf{53.99}} & \textcolor{suppSecond}{\textbf{76.07}} & \textcolor{suppBest}{\underline{\textbf{75.60}}} & \textcolor{suppBest}{\underline{\textbf{77.93}}} & \textcolor{suppSecond}{\textbf{66.23}} & \textcolor{suppSecond}{\textbf{75.18}} \\
\textbf{BAAR ($K=2048$)} & ViT/CLIP & \textcolor{suppBest}{\underline{\textbf{85.99}}} & \textcolor{suppSecond}{\textbf{93.14}} & \textcolor{suppSecond}{\textbf{74.58}} & \textcolor{suppBest}{\underline{\textbf{88.73}}} & \textcolor{suppBest}{\underline{\textbf{19.20}}} & \textcolor{suppBest}{\underline{\textbf{38.27}}} & \textcolor{suppBest}{\underline{\textbf{99.70}}} & \textcolor{suppSecond}{\textbf{99.97}} & \textcolor{suppBest}{\underline{\textbf{55.33}}} & \textcolor{suppBest}{\underline{\textbf{55.74}}} & \textcolor{suppBest}{\underline{\textbf{54.15}}} & \textcolor{suppBest}{\underline{\textbf{76.37}}} & \textcolor{suppSecond}{\textbf{75.48}} & \textcolor{suppBest}{\underline{\textbf{77.93}}} & \textcolor{suppBest}{\underline{\textbf{66.35}}} & \textcolor{suppBest}{\underline{\textbf{75.74}}} \\
\midrule
\multicolumn{18}{l}{\textit{Order 2}} \\
Plain SFT & ViT/CLIP & 52.50 & 75.56 & 67.28 & 83.21 & 15.90 & 35.97 & 97.58 & 99.87 & 43.57 & 41.77 & 18.91 & 44.84 & 38.55 & 42.50 & 47.76 & 60.53 \\
\midrule
LwF~\cite{li2017learning} & R50/IN & 25.20 & 49.00 & 41.90 & 63.30 & 8.70 & 18.40 & 91.30 & 95.50 & 27.90 & 28.30 & 12.70 & 28.80 & 8.60 & 8.00 & 30.90 & 41.60 \\
LSTKC~\cite{xu2024lstkc} & R50/IN & 39.80 & 64.30 & 51.10 & 65.50 & 10.90 & 22.40 & 92.80 & 97.00 & 27.30 & 27.00 & 6.90 & 20.40 & 25.20 & 26.00 & 36.30 & 46.10 \\
DKP~\cite{xu2024distribution} & R50/IN & 46.00 & 69.80 & 55.80 & 75.80 & 11.60 & 24.20 & 96.70 & 98.80 & 34.10 & 34.60 & 11.80 & 29.00 & 29.90 & 30.90 & 40.80 & 51.90 \\
DASK~\cite{xu2025dask} & R50/IN & 51.30 & 74.30 & 35.30 & 72.40 & 13.50 & 27.80 & 98.20 & 99.40 & 34.80 & 31.90 & 13.30 & 35.00 & 26.10 & 25.50 & 38.90 & 52.30 \\
DKC~\cite{cui2025dkc} & R50/IN & 51.80 & 72.70 & 57.20 & 77.90 & 13.00 & 27.00 & 98.10 & 99.00 & 38.20 & 37.90 & 15.40 & 35.30 & 31.90 & 32.10 & 43.70 & 54.60 \\
SCORE~\cite{xu2026score} & R50/IN & 55.30 & 77.30 & 65.00 & 81.10 & 14.40 & 32.70 & 98.90 & \textcolor{suppSecond}{\textbf{99.50}} & 36.50 & 35.40 & 19.90 & 44.50 & 34.50 & 35.10 & 46.40 & 57.90 \\
\textbf{BAAR ($K=512$)} & ViT/CLIP & \textcolor{suppSecond}{\textbf{85.75}} & \textcolor{suppSecond}{\textbf{93.17}} & \textcolor{suppSecond}{\textbf{74.23}} & \textcolor{suppSecond}{\textbf{87.29}} & \textcolor{suppSecond}{\textbf{18.23}} & \textcolor{suppSecond}{\textbf{36.73}} & \textcolor{suppSecond}{\textbf{99.72}} & \textcolor{suppBest}{\underline{\textbf{100.00}}} & \textcolor{suppSecond}{\textbf{56.41}} & \textcolor{suppSecond}{\textbf{56.90}} & \textcolor{suppSecond}{\textbf{53.51}} & \textcolor{suppSecond}{\textbf{75.82}} & \textcolor{suppSecond}{\textbf{75.44}} & \textcolor{suppSecond}{\textbf{77.21}} & \textcolor{suppSecond}{\textbf{66.19}} & \textcolor{suppSecond}{\textbf{75.30}} \\
\textbf{BAAR ($K=2048$)} & ViT/CLIP & \textcolor{suppBest}{\underline{\textbf{86.21}}} & \textcolor{suppBest}{\underline{\textbf{93.20}}} & \textcolor{suppBest}{\underline{\textbf{74.42}}} & \textcolor{suppBest}{\underline{\textbf{87.53}}} & \textcolor{suppBest}{\underline{\textbf{18.46}}} & \textcolor{suppBest}{\underline{\textbf{37.50}}} & \textcolor{suppBest}{\underline{\textbf{99.76}}} & \textcolor{suppBest}{\underline{\textbf{100.00}}} & \textcolor{suppBest}{\underline{\textbf{57.09}}} & \textcolor{suppBest}{\underline{\textbf{56.99}}} & \textcolor{suppBest}{\underline{\textbf{54.61}}} & \textcolor{suppBest}{\underline{\textbf{76.22}}} & \textcolor{suppBest}{\underline{\textbf{75.70}}} & \textcolor{suppBest}{\underline{\textbf{77.64}}} & \textcolor{suppBest}{\underline{\textbf{66.61}}} & \textcolor{suppBest}{\underline{\textbf{75.58}}} \\
\bottomrule
\end{tabular*}
\endgroup
\end{table*}

\begin{table*}[t]
\centering
\caption{CH-LReID results under re-indexing-free retrieval (\%). Order 1/2 correspond to RFL-ReID Order 8/9.}
\label{sup:tab:ch_compatible}
\begingroup
\scriptsize
\definecolor{suppBest}{RGB}{190,28,36}
\definecolor{suppSecond}{RGB}{31,77,166}
\setlength{\tabcolsep}{2pt}
\renewcommand{\arraystretch}{1.0}
\begin{tabular*}{\textwidth}{@{\extracolsep{\fill}}llrrrrrrrrrrrrrrrr@{}}
\toprule
Method & Backbone & \multicolumn{2}{c}{Market-1501} & \multicolumn{2}{c}{LTCC-SC} & \multicolumn{2}{c}{LTCC-CC} & \multicolumn{2}{c}{PRCC-SC} & \multicolumn{2}{c}{PRCC-CC} & \multicolumn{2}{c}{MSMT17} & \multicolumn{2}{c}{CUHK03} & \multicolumn{2}{c}{Mean} \\
\cmidrule(lr){3-4}\cmidrule(lr){5-6}\cmidrule(lr){7-8}\cmidrule(lr){9-10}\cmidrule(lr){11-12}\cmidrule(lr){13-14}\cmidrule(lr){15-16}\cmidrule(lr){17-18}
 & & $\mathrm{mAP}{\uparrow}$ & $\mathrm{R}@1{\uparrow}$ & $\mathrm{mAP}{\uparrow}$ & $\mathrm{R}@1{\uparrow}$ & $\mathrm{mAP}{\uparrow}$ & $\mathrm{R}@1{\uparrow}$ & $\mathrm{mAP}{\uparrow}$ & $\mathrm{R}@1{\uparrow}$ & $\mathrm{mAP}{\uparrow}$ & $\mathrm{R}@1{\uparrow}$ & $\mathrm{mAP}{\uparrow}$ & $\mathrm{R}@1{\uparrow}$ & $\mathrm{mAP}{\uparrow}$ & $\mathrm{R}@1{\uparrow}$ & $\mathrm{mAP}{\uparrow}$ & $\mathrm{R}@1{\uparrow}$ \\
\midrule
\multicolumn{18}{l}{\textit{Order 1}} \\
Plain SFT & ViT/CLIP & 61.52 & 74.38 & 47.13 & 65.23 & 11.97 & 22.96 & 90.31 & 92.98 & 37.87 & 37.62 & 30.20 & 47.30 & 76.24 & 78.00 & 50.75 & 59.78 \\
\midrule
LSTKC~\cite{xu2024lstkc} & R50/IN & 32.00 & 49.40 & 37.60 & 61.70 & 8.30 & 18.70 & 91.30 & 96.30 & 20.40 & 20.30 & 12.80 & 30.80 & 48.10 & 50.10 & 35.80 & 46.80 \\
Bi-C$^2$R~\cite{cui2025bi} & R50/IN & 56.00 & 70.40 & 52.80 & 72.90 & 10.00 & 19.10 & 93.60 & \textcolor{suppSecond}{\textbf{96.70}} & 23.40 & 22.90 & 21.60 & 45.00 & 42.20 & 43.40 & 42.80 & 52.90 \\
\textbf{BAAR ($K=512$)} & ViT/CLIP & \textcolor{suppSecond}{\textbf{84.40}} & \textcolor{suppSecond}{\textbf{92.37}} & \textcolor{suppSecond}{\textbf{67.32}} & \textcolor{suppSecond}{\textbf{84.65}} & \textcolor{suppSecond}{\textbf{16.51}} & \textcolor{suppSecond}{\textbf{34.69}} & \textcolor{suppSecond}{\textbf{99.15}} & \textcolor{suppBest}{\underline{\textbf{99.92}}} & \textcolor{suppSecond}{\textbf{54.43}} & \textcolor{suppSecond}{\textbf{54.47}} & \textcolor{suppSecond}{\textbf{53.38}} & \textcolor{suppSecond}{\textbf{74.55}} & \textcolor{suppSecond}{\textbf{75.31}} & \textcolor{suppSecond}{\textbf{77.00}} & \textcolor{suppSecond}{\textbf{64.36}} & \textcolor{suppSecond}{\textbf{73.95}} \\
\textbf{BAAR ($K=2048$)} & ViT/CLIP & \textcolor{suppBest}{\underline{\textbf{85.19}}} & \textcolor{suppBest}{\underline{\textbf{92.73}}} & \textcolor{suppBest}{\underline{\textbf{68.08}}} & \textcolor{suppBest}{\underline{\textbf{85.13}}} & \textcolor{suppBest}{\underline{\textbf{17.08}}} & \textcolor{suppBest}{\underline{\textbf{36.22}}} & \textcolor{suppBest}{\underline{\textbf{99.21}}} & \textcolor{suppBest}{\underline{\textbf{99.92}}} & \textcolor{suppBest}{\underline{\textbf{54.81}}} & \textcolor{suppBest}{\underline{\textbf{55.04}}} & \textcolor{suppBest}{\underline{\textbf{53.78}}} & \textcolor{suppBest}{\underline{\textbf{75.08}}} & \textcolor{suppBest}{\underline{\textbf{75.34}}} & \textcolor{suppBest}{\underline{\textbf{77.36}}} & \textcolor{suppBest}{\underline{\textbf{64.79}}} & \textcolor{suppBest}{\underline{\textbf{74.50}}} \\
\midrule
\multicolumn{18}{l}{\textit{Order 2}} \\
Plain SFT & ViT/CLIP & 14.82 & 18.91 & 67.28 & 83.21 & 15.90 & 35.97 & 68.72 & 74.70 & 35.49 & 35.31 & 5.66 & 6.12 & 23.93 & 22.93 & 33.12 & 39.59 \\
\midrule
LSTKC~\cite{xu2024lstkc} & R50/IN & 33.70 & 55.80 & 51.10 & 65.50 & 10.90 & 22.40 & 71.00 & 86.40 & 15.00 & 16.20 & 3.60 & 10.20 & 27.40 & 27.70 & 30.40 & 40.60 \\
Bi-C$^2$R~\cite{cui2025bi} & R50/IN & 43.90 & 65.10 & 58.90 & 76.50 & 12.20 & 23.50 & 76.60 & 88.10 & 18.40 & 18.30 & 16.60 & 33.70 & 34.50 & 35.20 & 37.30 & 48.60 \\
\textbf{BAAR ($K=512$)} & ViT/CLIP & \textcolor{suppSecond}{\textbf{85.52}} & \textcolor{suppSecond}{\textbf{92.84}} & \textcolor{suppSecond}{\textbf{68.67}} & \textcolor{suppSecond}{\textbf{83.45}} & \textcolor{suppSecond}{\textbf{16.36}} & \textcolor{suppBest}{\underline{\textbf{37.24}}} & \textcolor{suppSecond}{\textbf{99.04}} & \textcolor{suppSecond}{\textbf{99.90}} & \textcolor{suppSecond}{\textbf{56.14}} & \textcolor{suppBest}{\underline{\textbf{58.31}}} & \textcolor{suppSecond}{\textbf{51.64}} & \textcolor{suppSecond}{\textbf{72.71}} & \textcolor{suppSecond}{\textbf{75.83}} & \textcolor{suppSecond}{\textbf{78.07}} & \textcolor{suppSecond}{\textbf{64.74}} & \textcolor{suppSecond}{\textbf{74.65}} \\
\textbf{BAAR ($K=2048$)} & ViT/CLIP & \textcolor{suppBest}{\underline{\textbf{86.01}}} & \textcolor{suppBest}{\underline{\textbf{92.96}}} & \textcolor{suppBest}{\underline{\textbf{68.73}}} & \textcolor{suppBest}{\underline{\textbf{84.17}}} & \textcolor{suppBest}{\underline{\textbf{16.40}}} & \textcolor{suppSecond}{\textbf{36.73}} & \textcolor{suppBest}{\underline{\textbf{99.18}}} & \textcolor{suppBest}{\underline{\textbf{100.00}}} & \textcolor{suppBest}{\underline{\textbf{56.59}}} & \textcolor{suppSecond}{\textbf{58.11}} & \textcolor{suppBest}{\underline{\textbf{53.55}}} & \textcolor{suppBest}{\underline{\textbf{74.86}}} & \textcolor{suppBest}{\underline{\textbf{76.02}}} & \textcolor{suppBest}{\underline{\textbf{78.64}}} & \textcolor{suppBest}{\underline{\textbf{65.21}}} & \textcolor{suppBest}{\underline{\textbf{75.07}}} \\
\bottomrule
\end{tabular*}
\endgroup
\end{table*}

\section{Limitations and Future Work}

BAAR maintains task-specific recovery adapters, so storage,
per-stage recovery workload, and soft-routing inference cost
grow with the task sequence.
Phase~II revisits historical tasks after each backbone update,
and soft routing evaluates multiple pathways during inference.
Future work could explore adapter consolidation and sparse routing
to reduce these costs while preserving historical retrieval
performance and compatibility with cached galleries.
\end{document}